\pdfoutput=1
\documentclass[10pt,twocolumn,letterpaper]{article}
\usepackage[pagenumbers]{twocolumn}

\usepackage{cuted} %

\usepackage{currfile} %

\usepackage{caption} %

\usepackage{booktabs}\usepackage{array}
\usepackage{multirow}
\usepackage{enumitem}
\usepackage{placeins}
\definecolor{linkblue}{rgb}{0.21,0.49,0.74}
\usepackage[pagebackref,breaklinks,colorlinks,allcolors=linkblue]{hyperref}

\newcommand{\ci}[2]{\,[$#1$,\,$#2$]}

\title{Calibrated Spectral Rendering for Quantitative\\
Underwater Color Restoration}

\author{Grigory Solomatov \qquad Derya Akkaynak\\[4pt]
{\normalsize Hatter Department of Marine Technologies, University of Haifa, Haifa, Israel}\\
{\normalsize Interuniversity Institute for Marine Sciences, Eilat, Israel}}

\begin{document}
\maketitle

\begin{strip}
\vspace{-40pt}
    \centering
    \includegraphics[width=1\linewidth]{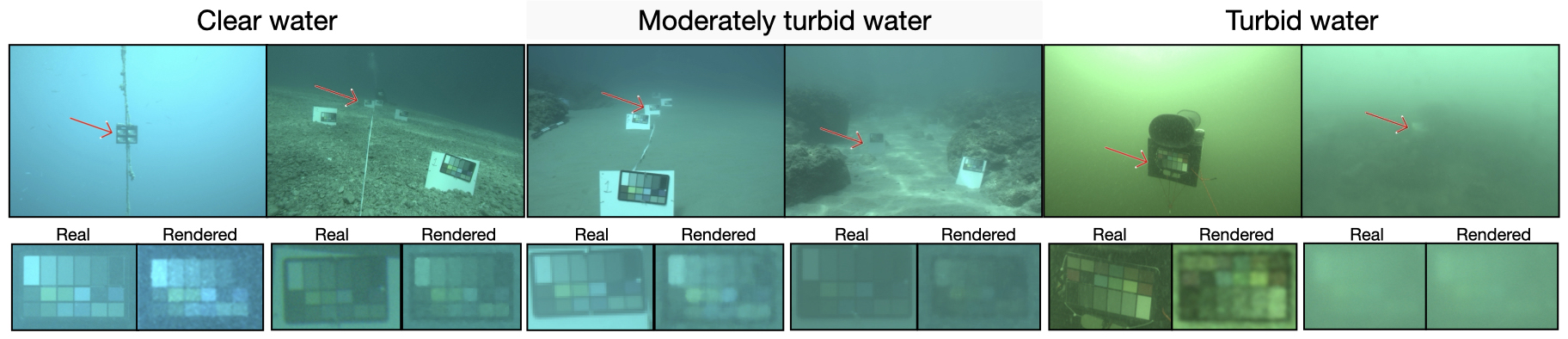}
   \captionsetup{hypcap=false}
    \captionof{figure}{Simulating real water, with measured error. Ground truth for real underwater photographs is available only where a color chart is placed, so restoration algorithms and their assumptions are hard to test on entire scenes. We adapt Mitsuba to underwater physics and fit the water in six optically diverse datasets, fitting using near-range color charts and validating on the far-range ones held-out. Top: an example scene from each dataset. Bottom: rendered charts corresponding to real ones marked with red arrows.}
    \label{fig:Fig1}\label{fig:teaser}
\end{strip}

\begin{abstract}
Underwater image restoration lacks ground truth: the water-free scene
cannot be observed, and the fidelity of synthetic data to real scenes is
difficult to establish. A tool to quantitatively establish when algorithms and their assumptions succeed and fail, and why, has been missing. We fitted a 3D spectral renderer to six scenes of diverse optical
conditions, with multiple color charts. It predicts
held-out real charts in linear camera RGB with 5--18\,\% error, the
closest estimate of ground truth now attainable underwater.  We asked: What can one image and depth map recover? What should a benchmark score? Which metrics are suitable? An RGBD image determines water-free chromaticity within 1.2\%, but not absolute
brightness ($-1$ to $+11$\%). Forward scatter, omitted by current
image formation models, makes up 1--57\,\% of the object signal. A
benchmark should score chromaticity, not RGB, against a white-balanced raw
image. On real charts, 12 restoration algorithms win 11 of 168 comparisons, are significantly worse in 140; a concurrent benchmark's opposite verdict
reverses under this baseline. Only Sea-thru
beats it, and on renders without forward scatter its error
halves. PSNR rankings are unrelated to chromaticity, and no-reference scores
select outputs worse in color than no correction. The test can be passed:
backscatter subtraction, and a U-Net trained on our
renders do well, but not when trained on per-channel
synthesis. We release the pipeline and 1,000
rendered scenes.
\end{abstract}

\section{Introduction}
\label{sec:intro}

In clear air, photographs can represent scene colors accurately enough for biologists to quantify how well an animal matches its background~\cite{arenasColorContrastStability2014}, or to detect signs of stress in plants~\cite{leeRGBImagebasedDrought2026}. Underwater, the same camera captures something else: water absorbs and scatters light at each wavelength differently as a function of the distance it travels, so the recorded
color of an object \emph{also} depends on the optical properties of the water, the object's depth from the surface, and its distance from the camera~\cite{akkaynak2018revised,mobley1994light}. Restoration methods aim to separate these effects from scene colors, using either physical models informed by an image and a range map~\cite{akkaynak2018revised,akkaynak2019seathru,berman2020squid} or learned mappings applied directly to the image~\cite{li2020uieb,islam2020funie,peng2023ushape}.

How well they succeed is hard to judge. Obtaining the ideal ground truth, the same scene without water, would mean draining the ocean. Short of that, real photographs lack per-pixel truth,
so restoration algorithms are often scored against targets picked by human raters~\cite{li2020uieb} or using no-reference metrics such as UIQM~\cite{panetta2016uiqm}. Direct color comparisons are typically limited to patches on color charts placed in the scene~\cite{akkaynak2019seathru,berman2020squid}. Simulated images
come with truth at every
pixel~\cite{li2020uwcnn,hou2020suid,maddali2026pisub,aghajanzadeh2026vlms},
but how closely they resemble real underwater photographs is difficult to establish, so it is unknown how far conclusions drawn from them hold in
real water. Without a ground truth of known accuracy, there is no way to tell which evaluation to trust, or whether any method gives colors usable as scientific measurements, or even plausible ones.

\begin{figure*}[t]
  \centering
  \includegraphics[width=\linewidth]{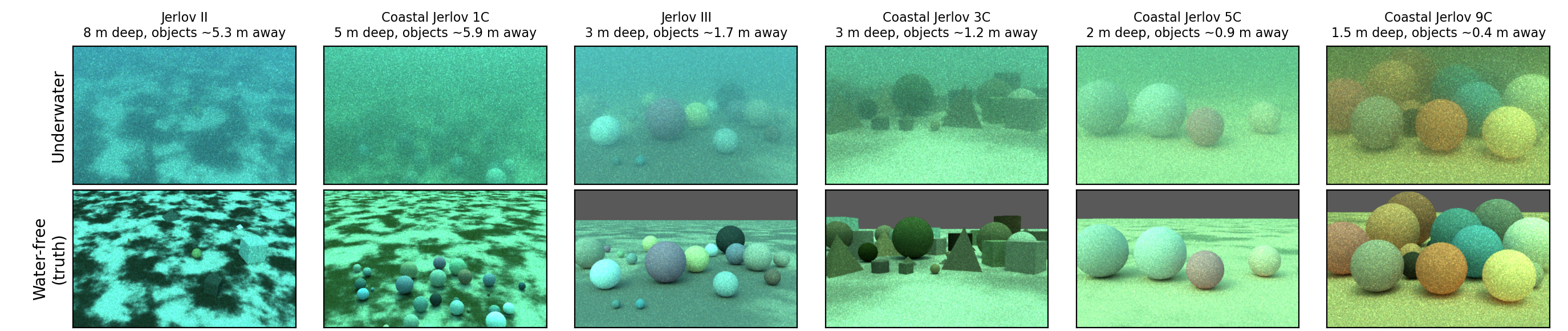}
  \caption{Released renders: 1000 scenes in 11 waters, clear ocean to
  coastal and the fitted Red Sea. Shown: one view in each of six of the
  more turbid waters, with camera depth and median object distance in the
  labels; top row underwater, bottom row
  the water-free truth at the same exposure. Each scene has 31-band
  spectra of the underwater image, the truth (inherent radiance: no
  water on the path, lit as at depth) and the scene in air, plus range
  and object masks. Linear camera RGB, one exposure per tile, sRGB
  gamma, no white balance; a $3\times3$ median filter reduces render
  noise for display.}
  \label{fig:scenes}
\end{figure*}

\begin{figure}[t]
  \centering
  \includegraphics[width=0.66\linewidth]{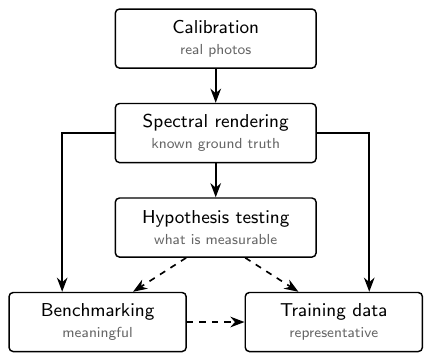}
  \caption{The proposed workflow for working without ground truth on
  the way to scientific color restoration. A spectral renderer is calibrated on real
  photographs from the regime of interest (here, color charts) and its
  error is measured on held-out charts. Hypothesis tests on these renders decide what
  a benchmark can score and against which baseline. Here the benchmark
  itself is run on real charts, so the renderer's error stays out of
  the scores, and the renderer synthesizes training data. Solid arrows
  carry data, dashed arrows carry conclusions.}
  \label{fig:protocol}
\end{figure}

We propose calibrated spectral rendering as a practical source of ground truth, and a workflow for using it (\cref{fig:protocol}). Its components
are not new: spectral path tracing in Mitsuba~3~\cite{jakob2022mitsuba3},
water properties from ocean optics~\cite{mobley1994light}, and known camera sensitivities~\cite{solomatov2023camera}.
What is new is that we fit the rendered water to real photographs of
color charts at six optically diverse sites, two from a published dataset~\cite{berman2020squid}, and four collected by us for this purpose. The datasets span clear, moderately turbid, and turbid waters, with particle scattering differing by an order of magnitude between them. Two also include diffuse downwelling irradiance measured \emph{in situ}, an independent check on the fitted water. Each contains the same kind of color chart, either multiple copies at different distances, or a single chart imaged from multiple distances. We fit the water to near-range charts and measure how well it predicts the far-range ones, which it was not fitted on. We call the fitted renderer a
\emph{twin} of the real water: it is consistent with the charts, but
its fitted water properties are not measurements. Every render comes with the exact water-free
image of the whole scene (\cref{fig:scenes}), which is not available for real underwater photographs. We outline each step of the workflow (\cref{fig:protocol}) below.

\paragraph{Calibration.} Calibrating a renderer means fitting its
water to real photographs from the conditions one wants to study and
measuring its error on photographs the fit never saw. We fit the water
to charts near the camera and predict charts farther away
(\cref{sec:calib}). In the dataset with six water bodies we have used, two each in clear, moderately
turbid and turbid water, the twin predicts the chromaticity of these
held-out charts, the color of a patch with its brightness removed,
within 0.6--2.8 rg units (one unit is a change of 0.01 in the red or
green share of $R+G+B$); their brightness is off by 5--18\,\%. Close to
the fitted charts the simpler per-channel model does as well; only at
three to four times the fitted distance is the twin clearly better. The set of waters is not fixed: anyone with photographs of color charts or other objects of known reflectances at several (known) distances, can calibrate a new water with the released pipeline and measure its error the same way.

\paragraph{Spectral rendering.} A calibrated renderer gives what no
photograph can: the same scene with the water removed, exactly, and with each pixel split into direct, forward-scattered, and backscattered light (\cref{sec:render}). Neither is available for real underwater photographs. In our renders, forward scatter, which per-channel image formation models for scattering media omit~\cite{nayarVisionBadWeather1999a,akkaynak2018revised}, effectively folding it into attenuation, makes up 1--57\,\% of each object’s signal. Additionally, because the scenes are spectral, they can be imaged through any sensor with known sensitivities: other cameras, multispectral and hyperspectral imagers, or the visual systems of marine animals, many of which are not trichromatic~\cite{marshallVisionLackVision2017}. This makes the same scenes useful beyond computer vision and image restoration, for example to choose a camera or filter for a survey, or to ask how an animal’s camouflage appears to the predators and prey that see it under real-world conditions.

\paragraph{Hypothesis testing.} Before scoring and benchmarking algorithms, we need the capability to check whether what we score can be recovered from a photograph, and that its baseline and metric behave as assumed (\cref{sec:test}). Here, none of the effects we test is new in kind; they follow from color
constancy~\cite{forsyth1990novel,finlayson1994diagonal} and ocean
optics~\cite{mobley1994light}, but the twin quantifies their size in real water. For example, we find that image and a range map fix the chromaticity of every object to within 1.2\% on real charts, but not its absolute brightness. Thus, a benchmark should score chromaticity. In many cases, a global white balance does about as well as applying a distance-dependent gain, so a white-balanced frame is a fair baseline. And PSNR ranks restoration algorithms independently of their color error, so a high PSNR does not mean that a successful color restoration is achieved.

\paragraph{Benchmarking.} A meaningful benchmark asks the question a scientist asks before using a restored image as a measurement: are its colors closer to the truth than a simple correction would give (\cref{sec:bench})? Many existing restoration networks were trained for overall
appearance, but they are frequently scored on color reconstruction. We evaluated them on real charts, with controls for
input format, fine-tuning and output tone curves, against an image
corrected white-balancing (gray world, a method that needs no color chart). This revealed no network does better at the SQUID dataset~\cite{berman2020squid}, one does
on a Red Sea dive and two on the five Sea-thru datasets~\cite{akkaynak2019seathru}. A concurrent
benchmark~\cite{aghajanzadeh2026vlms} with a weaker baseline found all
of them better; an observation we make to highlight the importance of the availability of high-quality, calibrated ground-truth. Importantly, we can show that the baseline can be beaten: subtracting the darkest
pixel value of each channel, a crude removal of backscatter, improves
on it at every source.

\paragraph{Training-data synthesis.} Rendered training data is critical to advance the field of underwater computer vision, which has lagged behind traditional vision primarily due to the logistics that prevent the collection of large, diverse datasets, and due to the lack of ground truth data. Hence, the ability to synthesize datasets that represents the water and physics of real photographs bridges a key research gap. We show that U-Net trained only on renders of synthetic scenes
improves on the camera frame at three of four real sources, while the
same network trained on per-channel renders improves at none; offset
removal does as well or better.

\section{Related work}
\label{sec:related}

Before trusting a restored color, one needs to know how restorers have
been tested so far, and how far the synthetic data behind those tests
resembles real water.

\paragraph{Simulating underwater images.} Synthetic training pairs come
from per-channel models of Jerlov ocean waters
(UWCNN~\cite{li2020uwcnn}, SUID~\cite{hou2020suid}), a learned water
model (WaterGAN~\cite{li2018watergan}), or richer image formation
models with forward scatter~\cite{ismiroglou2025seaing} or biology and
depth-varying light ($\pi$-SUB~\cite{maddali2026pisub}). Their realism
is usually judged by user studies, FID or no-reference scores.
Spectral simulators~\cite{boffety2012color,gutierrez2008ocean,monzon2024realtime}
are checked against path-traced references rather than photographs.
Blasinski et al.~\cite{blasinski2017underwater} fit the chart patches
in one RAW image and score the fit on the same patches, Nakath et
al.~\cite{nakath2021insitu} estimate light and water in a tank by
differentiable Monte Carlo rendering, and Optical Ocean
Recipes~\cite{schoentag2025recipes} reproduce Jerlov waters in a
physical tank. We fit a renderer to real charts in natural waters and
report how well it predicts charts left out of the fit.

\paragraph{Evaluating restorers.} Sea-thru~\cite{akkaynak2019seathru}
and SQUID~\cite{berman2020squid} provide real chart photographs together
with the distance from the camera at every pixel; SQUID scores angular
error on gray patches. Li and Cavallaro~\cite{li2022limits} show that
UIQM, UCIQE and related no-reference scores rate underwater images
poorly, and Osmosis~\cite{barnathan2024osmosis} questions the reference
targets of UIEB. Aghajanzadeh et al.~\cite{aghajanzadeh2026vlms} score
restorers on generated scenes by the color difference $\Delta E_{00}$
at the lightness of the truth. In color constancy, methods are compared
with gray-world and do-nothing
baselines~\cite{barnard2002comparison,hordley2006reevaluation}; the
underwater evaluations above typically are not. Our test of whether
rankings on renders carry over to real photographs follows the
Sim2Real test of robotics~\cite{kadian2020sim2real}.

\paragraph{What was already known.} A per-channel gain that removes most
of a change of light is the von Kries model, and Finlayson et
al.~\cite{finlayson1994diagonal} give conditions under which it holds.
One image cannot separate light from reflectance, because a brighter
light on a darker surface gives the same pixel~\cite{forsyth1990novel}.
The attenuation seen in an image differs from the beam attenuation of
the water, both because camera bands are
broad~\cite{akkaynak2017space,akkaynak2018revised} and because of
forward scatter~\cite{mobley1994light}, which the Jaffe--McGlamery
model includes~\cite{mcglamery1980,jaffe1990}. Conditions for
recovering color in principle are derived
in~\cite{solomatov2026conditions}. What we add is how large these
effects are on real charts.

\section{Calibration and spectral rendering}
\label{sec:valid}
\label{sec:framework}

The abstract's first question is how close a fitted renderer can come
to real water. This section describes the renderer, fits it to real
charts, and measures its error on charts the fit never saw.

\paragraph{Renderer.} We render with Mitsuba~3~\cite{jakob2022mitsuba3}
in spectral mode (30 bands, 400--700\,nm). Scattering follows a
Fournier--Forand phase function~\cite{fournier1994} plus a molecular
term. Patches use the chart's in-situ reflectances, and the camera its
measured spectral sensitivities~\cite{physlight2025}. The water has a
few free parameters: particle scattering and its forward peak, dissolved
absorption, the level and color of light at depth, and the share of
skylight. Depth below the surface is also fitted where it was not
measured. Each render gives the camera image and the \emph{inherent
radiance} of every object, the light it would send to the camera with
the water removed, and splits the image into direct, forward-scattered
and backscattered light. This truth is useful only if the renders agree
with real water.

\subsection{Calibration}
\label{sec:calib}

\paragraph{Fitting and scoring.} We fit the water on the charts nearest
the camera and predict the farther charts. The fit minimizes the
difference between the logs of rendered and real linear camera RGB,
with one gain per color channel and recording session and no per-frame
adjustment. On the held-out charts we report the \emph{level error},
the median $|\ln(\text{real}/\text{model})|$ over patches and channels
(0.047 means about 4.7\,\% error in brightness). Because we later score
restorers by chromaticity, the color of a patch with its brightness
removed (\cref{sec:scores}), we also report the twin's error in it. For
comparison we fit the per-channel (Beer--Lambert) model that most
restorers assume, with a veil (an additive backscatter term), on the
same near/far split.

\begin{table}[t]
  \centering
  \small
  \setlength{\tabcolsep}{1.8pt}
  \begin{tabular}{@{}llrrr@{}}
    \toprule
    water, site & range [m] & rg$\times$100 & level & per-channel \\
    \midrule
    \multicolumn{5}{@{}l}{\emph{clear}} \\
    \quad Red Sea dive & 1.0--11.6 & -- & 0.047 & 0.038 \\
    \quad Red Sea 2017, 2 cams & 3.5--12.1 & 1.4--2.5 & .14--.18 & -- \\
    \multicolumn{5}{@{}l}{\emph{moderately turbid}} \\
    \quad Mediterranean A & 2.5--12.5 & 0.7 & 0.13 & 0.11 \\
    \quad Mediterranean B & 1.0--14.0 & 2.8 & 0.15 & 0.16 \\
    \multicolumn{5}{@{}l}{\emph{turbid}} \\
    \quad Florida A & 0.56--4.3 & 1.9 & 0.13 & 0.10 \\
    \quad Southeast Asia A & 0.17--2.15 & 0.6 & 0.13 & 0.084 \\
    \bottomrule
  \end{tabular}
  \caption{Error of the twin on held-out real chart photographs in six
  natural waters, two per water type, when fitted on near charts and
  scored on far ones. Range: chart distance from the camera. rg: chromaticity
  distance$\times$100. Level: median
  $|\ln(\text{real}/\text{model})|$ in linear camera RGB. Last column:
  level error of a per-channel Beer--Lambert model with veil
  fitted on the same charts. The Red Sea dive
  reports level only (RAW images, four charts). Mediterranean A and B are SQUID
  sites~\cite{berman2020squid}. Per-site details: Supp.~S23.}
  \label{tab:valid}
\end{table}

\paragraph{Accuracy on held-out charts.} The six waters span an order of
magnitude in particle scattering, from the clear Red Sea
($b_p\approx0.12$\,m$^{-1}$) to turbid Southeast Asia A
($b_p\approx2$\,m$^{-1}$), photographed with five cameras
(\cref{fig:teaser}, \cref{tab:valid}). Most of the level error comes
from light that changes from frame to frame, which a fixed gain cannot
follow. Horizontal views constrain the water along the line of sight
more than the light coming down from the surface, so depth cannot be
determined at Florida A, and at the Red Sea the model's diffuse
attenuation $K_d$ in the blue is 0.6--0.75$\times$ the measured one. Two
modeling choices were made after seeing held-out errors (Supp.~S23).
The twin's light field is therefore less certain than its chromaticity,
and since 17 waters fit the Red Sea dive equally well (\cref{sec:test}),
its fitted water properties are consistent with the charts but are not
measurements.

\label{sec:necessary}

\begin{figure}[t]
  \centering
  \includegraphics[width=0.8\linewidth]{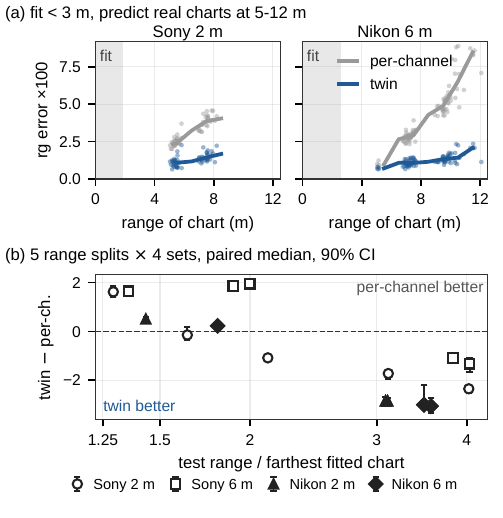}
  \caption{Twin against the per-channel model on real Red Sea 2017 charts
  (Sony and Nikon cameras, 2 and 6\,m depth), both fitted on the same
  charts. (a) Both fitted on charts nearer than 3\,m and scored on
  held-out real charts at 5--12\,m. Dots are charts and lines are medians
  per 1\,m. (b) Median paired difference in chromaticity error for five
  near/far splits, with 90\,\% intervals, against how far beyond the
  fitted range the test charts lie; below 0 the twin is better.}
  \label{fig:extrap}
\end{figure}

\paragraph{Near and far.} Within the fitted distances the twin is no
better than the per-channel model, which has the lower level error at
four of five sites in \cref{tab:valid}. The twin predicts better when
charts lie well beyond the fitted distances. On the Red Sea 2017 tape
line we fit both models on charts nearer than 3\,m and predict 251
charts at 5--12\,m, three to four times the farthest fitted distance
(\cref{fig:extrap}): the twin's chromaticity error is 1.1--1.9 rg units
against 2.5--4.7 for the per-channel model. With test charts only
1.3--1.8$\times$ beyond the fit, the per-channel model is better at all
four sets. A likely reason is that near charts alone do not separate a
per-channel model's attenuation from its veil, while the twin ties both
to the same water through its spectra and phase function. A fitted
water moved to another camera or depth works in only six of twelve
pairs in each direction.

\subsection{Spectral rendering}
\label{sec:render}

Real charts give truth only on a few flat patches at a few distances; a
render gives it at every pixel (\cref{fig:scenes}). Real photographs
cannot show the same scene without water, so on real data alone one
cannot compute PSNR against a water-free image, ask how many waters
explain the same photographs equally well, or split an object's signal
into direct and forward-scattered light. The twin can do all three,
with the error measured above, and we use it to choose what the
benchmark scores (\cref{sec:test}) and to make training data
(\cref{sec:train}). We do not propagate the twin's uncertainty into
these uses, and because its error is as large as the gaps between close
restorers (\cref{sec:test}), we never use it to rank them.

\section{Hypothesis testing}
\label{sec:test}

The abstract's second question is what one image with range can tell
about an object's color, and therefore what a benchmark should score
and against which baseline. If a score includes a quantity that no
method can recover from the image, that quantity only adds noise to the
ranking, and if the baseline is too weak, a restorer gets credit for
work a white balance would do. We test such assumptions on the twin,
where truth is exact, and check each on real charts. \Cref{tab:hyp}
lists the six tests; Supp.~S22 gives each in full. None of the effects
is new in kind, since color constancy and ocean optics predict each
direction; what we measure is their size in real water.

\begin{table}[t]
  \centering
  \small
  \setlength{\tabcolsep}{2.5pt}
  \renewcommand{\arraystretch}{1.08}
  \begin{tabular}{@{}>{\raggedright\arraybackslash}p{0.38\linewidth}>{\raggedright\arraybackslash}p{0.27\linewidth}>{\raggedright\arraybackslash}p{0.29\linewidth}@{}}
    \toprule
    hypothesis & result & consequence for the benchmark \\
    \midrule
    H1 one image determines restored color, brightness included & partly: chromaticity yes (1.2--2.1\,\%), brightness no ($-1$ to ${+}11$\,\%) & score chromaticity \\
    H2 removing the water needs more than a gain per channel & rejected: one gain per image leaves ${\le}1.1$ rg per distance; a gain per chart does not help & white balance as baseline \\
    H3 attenuation seen in images equals beam attenuation $c$ & rejected: 0.26--0.80\,$c$ & score color, not water \\
    H4 forward scatter is negligible & rejected: 1--57\,\% of object signal & keep it in training data \\
    H5 restorer rankings on renders match those on real photos & depends on site: $\tau=0.32$--$0.68$ & trust gaps above twin error \\
    H6 against exact truth, PSNR ranks restorers like chromaticity error & rejected: $\tau=-0.38$ to $+0.04$ & do not score PSNR \\
    \bottomrule
  \end{tabular}
  \caption{Six hypotheses tested with the twin, each checked on real
  charts, and what each result implies for the benchmark. Full tests: Supp.~S22.}
  \label{tab:hyp}
\end{table}

\paragraph{H1: one image determines restored color, brightness included.}
A restorer outputs each object's color as the camera would record it
without water. Reflectance is out of reach from the start, because a
brighter light on a darker surface gives the same
image~\cite{forsyth1990novel}. The water-free color is a separate
question, because a different water also changes the light that
reaches each object. We test it on the 485 real chart crops of the Red
Sea dive, 1--11.6\,m from the camera, with known distance. For each of
675 candidate waters we refit paints, light and camera gains to the
photographs. The images cannot tell apart the 17 waters whose fit error
is within 2\,\% of the best, yet across them the restored chromaticity
of every patch agrees within 1.2\,\% and 99.3\,\% of patch pairs keep their
brightness order, while restored absolute
brightness spreads from $-1$ to $+11$\,\%. This is one plate at one
site, and the candidates come from one model family, so H1 is only
partly supported and only there. It agrees with what color constancy
predicts, and we score chromaticity.

\paragraph{H2: removing the water needs more than a gain per channel.}
If it did, a white balance would be a weak baseline. With the measured
camera curves, the best per-channel gain from the attenuated direct
signal of the chart patches to their water-free signal, as in the
diagonal model of color constancy~\cite{finlayson1994diagonal}, leaves
at most 1.1 rg units of chromaticity error at 4\,m in six standard ocean
(Jerlov) and coastal waters. This gain changes with distance, but a
white balance applies one per image. On 39 real SQUID frames whose
charts lie 2.1--6.4\,m apart, a separate gain for each chart does no
better than one gain per image
(4.96 against 4.79 rg units), so near and far objects in one frame need
almost the same correction. We therefore use the camera frame after a
white balance as the baseline. Backscatter, the light scattered by the
water toward the camera, adds an offset that a gain cannot remove, so
subtracting one offset per channel gives a simple reference that a
restorer should also beat.

\begin{figure*}[t]
  \centering
  \includegraphics[width=0.9\linewidth]{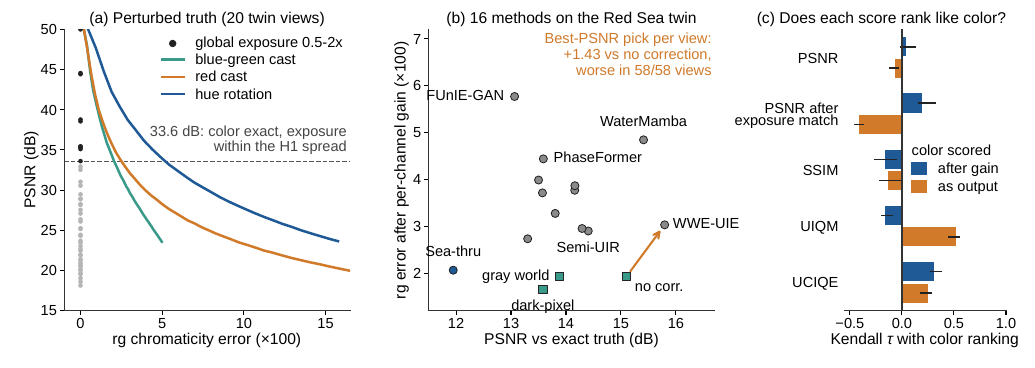}
  \caption{PSNR against exact truth, on the twin of the Red Sea dive.
  (a) Controlled changes of the rendered truth
  itself (20 views): PSNR against chromaticity error for a global
  exposure change (dots; chromaticity error 0 by construction) and for
  a blue-green cast, a red cast and a hue rotation. Dashed line:
  the lowest PSNR inside the brightness spread one image cannot resolve
  (H1; black dots); even within it, perfect color
  scores at most 33.6\,dB. (b) Sixteen methods,
  median over 58 views: PSNR (horizontal) against chromaticity error
  after the chart-assisted gain (vertical). (c) Kendall $\tau$ between
  each score's method ranking and the chromaticity ranking, 90\,\%
  bootstrap intervals over views; $+1$ means the score ranks methods like
  color.}
  \label{fig:metric}
\end{figure*}

\paragraph{H3: attenuation seen in images equals beam attenuation $c$.}
It does not: attenuation seen in an image is 0.26--0.80 of the beam
attenuation $c$ and depends on target size, so we score restored color
rather than estimated water.

\paragraph{H4: forward scatter is negligible.} It is not.
Counting as forward-scattered all light not on the direct path, as in
the Jaffe--McGlamery model~\cite{mcglamery1980,jaffe1990}, forward
scatter makes up 1--57\,\% of each object's signal in our renders:
1--3\,\% in the clearest ocean water, 40--44\,\% in the fitted Red Sea
water and 51--57\,\% in coastal water.
This share depends on where one draws the line between direct light and
light scattered through very small angles, and on the fitted phase
function, so we read it as the size of the effect in our model, not as
a property of real water. Removing forward scatter from the renders
more than halves Sea-thru's chromaticity error (Supp.~S22), so we keep
it in training data.

\paragraph{H5: restorer rankings on renders match those on real photos.}
In three waters, one per type, we render twins of the real chart frames
and compare how sixteen restorers rank by chromaticity error on the
renders and on the real frames. Kendall $\tau$ is 0.68 on the Red Sea
dive and falls to 0.32 at Florida A over its full range, so H5 holds at
some sites but not in general. The twin's error per method, 0.5--3.4 rg
units, is as large as the gaps between restorers (median pair
0.8--1.7). We therefore use the twin for large effects, rechecked on
real charts, and run the benchmark itself on real charts only.

\paragraph{H6: against exact truth, PSNR ranks restorers like
chromaticity error.}
\label{sec:metrics}\label{sec:psnr}
PSNR against a reference image is the field's main score, and its usual
weakness is the reference, since UIEB targets are picked by
raters~\cite{li2020uieb,barnathan2024osmosis}. The twin's reference is
exact, so we compute PSNR on object pixels of its 8-bit sRGB renders of
the Red Sea chart scenes (58 views) against the water-free render at
the input's exposure, for sixteen methods (twelve networks, Sea-thru,
gray world, darkest-pixel subtraction and no correction), and compare
it with their chromaticity error (\cref{fig:metric}).

On the Red Sea renders the two rankings are unrelated: Kendall $\tau$ is
$+0.04$ \ci{-0.01}{0.13}, and in 48\,\% of method pairs whose
chromaticity errors differ by at least 0.5 rg units PSNR prefers the
one with worse color. On twins of SQUID and Florida A the result
repeats ($\tau$ down to $-0.38$), so H6 is rejected. Part of this
follows from the target: PSNR penalizes brightness, which one image
cannot recover (H1). In \cref{fig:metric}a, scaling the exposure of the
truth itself by 0.82 leaves chromaticity intact yet costs as much PSNR
(30\,dB) as a hue rotation of 7.8 units (about 15$^\circ$).
\Cref{fig:metric}c also shows PSNR after an exposure match.

\paragraph{No-reference scores.} Restorers are also chosen and tuned
with no-reference scores, which need no truth. When UIQM~\cite{panetta2016uiqm},
UCIQE~\cite{yang2015uciqe} and three learned scores each pick one
output per real chart image, all of them pick outputs with worse
chromaticity than no correction at three or four of the four real
sources (Supp.~S10). Of 13 recent restoration papers we surveyed, all
report PSNR and 12 UIQM, but none reports a chart or chromaticity error
against truth (Supp.~S10).

\begin{table*}[t]
  \centering
  \small
  \begin{tabular}{@{}lrrr@{\hspace{8pt}}rrr@{\hspace{8pt}}rrr@{}}
\toprule
 & \multicolumn{3}{c}{Chromaticity, deployable} & \multicolumn{3}{c}{Chromaticity, per-channel gain} & \multicolumn{3}{c}{RGB error, per-channel gain}\\
\cmidrule(lr){2-4}\cmidrule(lr){5-7}\cmidrule(l){8-10}
 & Red Sea & SQUID & Dives & Red Sea & SQUID & Dives & Red Sea & SQUID & Dives\\
\midrule
Baseline (median) & 3.69 & 4.42 & 6.06 & 2.42 & 4.95 & 2.66 & 16.6 & 35.7 & 15.2\\
\midrule
Deep SESR & +12.76$^{\downarrow}$ & +8.05$^{\downarrow}$ & +5.73$^{\downarrow}$ & +2.36$^{\downarrow}$ & +2.67$^{\downarrow}$ & +5.71$^{\downarrow}$ & +1.68$^{\downarrow}$ & +0.26 & +11.84$^{\downarrow}$\\
FUnIE-GAN & +4.20$^{\downarrow}$ & +6.98$^{\downarrow}$ & +0.19 & +1.99$^{\downarrow}$ & +2.33$^{\downarrow}$ & +5.03$^{\downarrow}$ & +2.15$^{\downarrow}$ & +1.53 & +16.31$^{\downarrow}$\\
FUnIE-GAN-UP & +0.76$^{\downarrow}$ & +3.31$^{\downarrow}$ & $-$0.19 & +1.56$^{\downarrow}$ & +2.00$^{\downarrow}$ & +3.68$^{\downarrow}$ & $-$0.18 & +0.10 & +10.92$^{\downarrow}$\\
Phaseformer & +0.92$^{\downarrow}$ & +1.91$^{\downarrow}$ & +3.05$^{\downarrow}$ & +1.73$^{\downarrow}$ & +0.65 & +3.28$^{\downarrow}$ & $-$0.02 & $-$0.77 & +11.07$^{\downarrow}$\\
Reti-Diff & $-$0.10 & +8.19$^{\downarrow}$ & +1.48$^{\downarrow}$ & \textbf{$-$0.91}$^{\uparrow}$ & +0.93$^{\downarrow}$ & +4.19$^{\downarrow}$ & +0.63 & $-$0.97 & +8.92$^{\downarrow}$\\
Semi-UIR & +3.45$^{\downarrow}$ & +3.70$^{\downarrow}$ & +1.33$^{\downarrow}$ & +0.03 & +0.18 & +3.55$^{\downarrow}$ & +1.32 & $-$0.82 & +5.23$^{\downarrow}$\\
Shallow-UWnet & +3.17$^{\downarrow}$ & +1.27$^{\downarrow}$ & \textbf{$-$1.36}$^{\uparrow}$ & +1.09$^{\downarrow}$ & +0.75$^{\downarrow}$ & +3.74$^{\downarrow}$ & +0.46$^{\downarrow}$ & +0.26 & +9.45$^{\downarrow}$\\
Spectroformer & +12.87$^{\downarrow}$ & +10.97$^{\downarrow}$ & +2.47$^{\downarrow}$ & +2.24$^{\downarrow}$ & +1.17$^{\downarrow}$ & +5.27$^{\downarrow}$ & +2.70$^{\downarrow}$ & +4.38$^{\downarrow}$ & +12.93$^{\downarrow}$\\
U-shape & +6.61$^{\downarrow}$ & +9.96$^{\downarrow}$ & +5.20$^{\downarrow}$ & +1.41$^{\downarrow}$ & +1.86$^{\downarrow}$ & +4.37$^{\downarrow}$ & +2.21$^{\downarrow}$ & +3.96$^{\downarrow}$ & +16.02$^{\downarrow}$\\
WaterMamba & +10.42$^{\downarrow}$ & +6.93$^{\downarrow}$ & +1.92$^{\downarrow}$ & +1.52$^{\downarrow}$ & +1.08$^{\downarrow}$ & +4.94$^{\downarrow}$ & +0.69$^{\downarrow}$ & +2.11 & +9.54$^{\downarrow}$\\
WaterNet & \textbf{$-$0.55}$^{\uparrow}$ & +1.44$^{\downarrow}$ & \textbf{$-$0.78}$^{\uparrow}$ & +0.09 & +0.08 & +3.59$^{\downarrow}$ & $-$0.06 & +2.07 & +8.04$^{\downarrow}$\\
WWE-UIE & +5.49$^{\downarrow}$ & +3.48$^{\downarrow}$ & +1.50$^{\downarrow}$ & +0.70$^{\downarrow}$ & +0.89$^{\downarrow}$ & +3.09$^{\downarrow}$ & +1.44$^{\downarrow}$ & +1.79 & +13.34$^{\downarrow}$\\
\bottomrule
\end{tabular}

  \caption{Twelve restorers on three sources of real chart photographs
  (\cref{tab:audit}; Dives: the five Sea-thru dives); negative is better.
  Deployable: network minus the raw frame under gray world, no gain on
  either; top row is the baseline median. Per-channel gain: network
  minus raw frame, both after the same chart-fitted gain (\cref{sec:scores}).
  RGB error in points. $\downarrow$: worse, $\uparrow$ (bold): better,
  at Holm-adjusted $p<0.05$ (deployable: over all rows and sources;
  gain columns: over all 144 network comparisons); unmarked: not
  significant.}
  \label{tab:nets}
\end{table*}

\section{Benchmarking}
\label{sec:bench}
\label{sec:results}

The abstract's third question is whether public restorers give colors
closer to the truth than a white-balanced raw frame. The networks below
were trained on 8-bit sRGB images to look good, against targets picked
by raters, and none of them claims colorimetric accuracy, so a loss to a
white balance is no criticism of what they were built for. We score
them for color because that is what a biologist needs to know before
using a restored image as a measurement.

\subsection{How scores are computed}
\label{sec:scores}

Every score compares a restored chart patch with its truth. For patch
$p$ let $x_p$ be the method's output in linear camera RGB (8-bit network
outputs are converted back to linear) and $t_p$ the truth: on real
charts, the patch's in-situ effective reflectance, the chart's
reflectance as the camera sees it under the local light. On the Red Sea
plate it is measured from the plate itself, not taken from the twin,
and the white and black patches, which set its scale, are not scored;
SQUID and the Sea-thru dives use the chart truth released with each
set (Supp.~S1). On
twin renders, its exact water-free camera RGB.

\paragraph{Chromaticity.} The primary score, with $r=R/(R+G+B)$ and
$g=G/(R+G+B)$, is the Euclidean distance between the $(r,g)$ of $x_p$
and of $t_p$, times 100, so it ignores brightness, as H1 requires. One
rg unit is a shift of 0.01 in these fractions: a mid-gray patch whose
red share goes from 0.33 to 0.35 is two units off. The secondary
\emph{RGB error} is the median over channels of $|x_{p,c}/t_{p,c}-1|$
in percent.

\paragraph{Aggregation and settings.} We drop patches with truth below
0.01 and the white and black patches of the Red Sea plate, keep images
with at least nine patches, and take the median over patches and then
over images. A method's score is its paired difference from the raw
frame on the same patches, so negative means better. In the
\emph{deployable} setting no truth is used: the baseline is the raw
frame under a white balance that needs no chart. In the
\emph{chart-assisted} setting every output, the raw frame included, gets
one gain per channel and image, fitted to $t$ on all patches but the one
scored.

\subsection{Protocol}
\label{sec:protocol}
\label{sec:data}
\label{sec:methods}

\begin{table}[!h]
  \centering
  \footnotesize
  \setlength{\tabcolsep}{2pt}
  \renewcommand{\arraystretch}{1.05}
  \begin{tabular}{@{}>{\raggedright\arraybackslash}p{0.2\linewidth}>{\raggedright\arraybackslash}p{0.78\linewidth}@{}}
    \toprule
    \multicolumn{2}{@{}l}{\emph{Calibration (\cref{sec:calib}), per site}} \\
    free & particle scattering and forward peak, dissolved absorption, light level and color at depth, skylight share; depth where not measured; one gain per channel and session \\
    fit / held out & charts nearest the camera / farther charts, never seen by the fit; same split for the per-channel model \\
    \midrule
    \multicolumn{2}{@{}l}{\emph{Benchmark (\cref{sec:bench}), real charts only}} \\
    truth & in-situ effective reflectance of each patch, in linear camera RGB \\
    sources & Red Sea dive: one plate, 58 frames; SQUID: four sites, 42 images; Sea-thru: five dives, 121 chart views; never pooled \\
    unit & one image: median over its patches, paired with the raw frame on the same patches; then median over images \\
    clustering & images of one source share a dive and a plate, so intervals are per source, and only effects repeated across sources are claimed \\
    network input & official weights and test preprocessing on the 8-bit sRGB frame; output converted back to linear, and as a control with a power or free monotone curve per channel (\cref{sec:fair}) \\
    primary & gray world on the raw frame, the simplest white balance that needs no chart (no claim of pre-registration) \\
    sensitivity & max-RGB, shades of gray, and each after offset subtraction; chart-fitted gain as an oracle no white balance can beat \\
    \bottomrule
  \end{tabular}
  \caption{What was fitted, what was held out, and how the benchmark is
  scored. Per-site fit details: Supp.~S23; statistics: Supp.~S1.}
  \label{tab:audit}
\end{table}

\paragraph{Data and methods.} The benchmark sources range from clear to
moderately turbid water (\cref{tab:valid}); no turbid site is
benchmarked. The Red Sea dive has 58 RAW frames of four DGK charts on
one plate (Sony A7C\,II, 0.7--11.6\,m from the camera). Twelve public
networks run as released (\cref{tab:nets}). Each receives the 8-bit
sRGB rendering of the linear frame (one global exposure, no white
balance), and its output is converted back to linear with the inverse
sRGB curve. \emph{Offset removal}
subtracts the darkest pixel level of each channel, and
\emph{Sea-thru}~\cite{akkaynak2019seathru} runs with default settings
and measured range. Gray world is the primary baseline; the other white
balances are a sensitivity check, since picking the best of several
would favor whichever side we wanted. Differences are paired per image,
with 90\,\% stratified bootstrap intervals, and called better or worse
only at Holm-adjusted $p<0.05$ (Supp.~S1).

\subsection{Controls that favor the networks}
\label{sec:fair}
\label{sec:escape}

A network could lose for reasons unrelated to color, such as exposure,
the 8-bit sRGB input, a cast it was never asked to remove, or a tone
curve, and each has a control. Re-exposing inputs so that no patch
saturates changes nothing. Four networks fine-tuned on linear renders
with a chromaticity loss stay worse than the raw frame on the real Red
Sea charts (3.0--4.9 against 2.4 units; Supp.~S21). When every method and the raw frame get a power
curve or a free monotone curve per channel, fitted with the scored patch
left out, no network beats the raw frame at any source; the raw frame with a
power curve (1.26) beats every network under any curve (best 1.65;
Supp.~S20). In
the other direction, the benchmark can reward a real improvement:
offset removal improves chromaticity over the raw frame at all three
sources ($-0.51$ to $-0.99$ units), and a synthetic restorer that moves
the raw frame 30\,\% of the way to the truth beats the baseline in 12 of
14 baseline--source combinations.

\subsection{Networks rarely beat a white balance on color}
\label{sec:headline}

Under gray world, three of 36 network--source comparisons are better
(\cref{tab:nets}): WaterNet on the Red Sea dive ($-0.55$ from a baseline
median of 3.69), and WaterNet and Shallow-UWnet on the five dives
($-0.78$, $-1.36$). None is better at SQUID, and no network
is better at all three sources. Because comparisons within a source
share images, we read these as three findings about particular dives,
not as a rate, and the result covers charts in clear to moderately
turbid water only. The other white balances add at most one network
(Supp.~S1). With the chart-fitted gain on both sides, only Reti-Diff on the Red Sea dive is better ($-0.91$ from 2.42), and
on RGB error no network is better than the raw frame at any source. Sea-thru with measured range clearly beats
the deployable baseline only on the Red Sea dive.

\paragraph{The baseline sets the outcome.} The concurrent benchmark
of~\cite{aghajanzadeh2026vlms} scores $\Delta E_{00}$ at the truth's
lightness against the unprocessed raw frame. Applied to our real charts
(536 images), this protocol reproduces their result, with all 60
network--site pairs better than the raw frame. If the raw frame instead
gets a gray-world white balance, only 3--4 pairs stay better and 38--42
become worse, on their metric and on ours (Supp.~S15). The baseline choice flips the conclusion on these charts, as color
constancy anticipates~\cite{barnard2002comparison,hordley2006reevaluation}.

\section{Training-data synthesis}
\label{sec:train}\label{sec:method}

The abstract's last question is whether the renders are faithful enough
to train on. As a feasibility check, we train a U-Net to output
chromaticity from 463 renders of painted objects on a seafloor in
standard ocean waters and one fitted water; the real test scenes were
never rendered, and no real image is used for training or model choice.
On real charts it beats the camera frame on the Red Sea dive
($-0.75$\ci{-0.90}{-0.60}), at SQUID and on the coastal pool (Supp.~S25),
but it is worse on the five dives. Trained on per-channel renders of the
same scenes, it never beats the camera frame. Without forward scatter in
the renders, 45--72\,\% of the improvement is lost (Supp.~S18). Offset
removal beats the network on the reef sources and ties it elsewhere, so
this shows that the renders carry useful signal, not that they yield a
better restorer.

\section{Limits and conclusion}
\label{sec:limits}
\label{sec:conclusion}

\paragraph{Limits.} Fitted water properties are not measurements; the
benchmark covers clear to moderately turbid water.

\paragraph{Conclusion.} A validated spectral renderer, with its error measured, makes it possible to test what real photographs alone cannot: what one image reveals about water-free color, whether evaluation metrics track color accuracy, and how rendering choices affect training and restoration. Real charts remain essential for measuring simulation error and benchmarking. Our finding that pretrained restoration algorithms rarely outperform white balance shows why these checks matter: conclusions depend on the reference, baseline, and metric used to draw them. By connecting controlled simulation to measurements in real water, our pipeline fills a critical gap in underwater computer vision: a tool to test restoration assumptions and quantify their consequences before drawing conclusions about performance. It provides a foundation for establishing when restored colors can support scientific measurement. As others contribute datasets, the pipeline can extend to new waters and imaging conditions, with its accuracy measured at each step.

\section*{LLM Usage Statement}
LLM agents (Anthropic Claude) wrote and ran the evaluation code, analyzed
results, and helped draft and edit text and figures. The authors wrote
substantial parts of the text, revised all of it, directed the research,
checked the results, and take responsibility for all content.

{
    \small
    \bibliographystyle{ieeenat_fullname}
    \bibliography{main}

\begin{thebibliography}{46}
\providecommand{\natexlab}[1]{#1}
\providecommand{\url}[1]{\texttt{#1}}
\expandafter\ifx\csname urlstyle\endcsname\relax
  \providecommand{\doi}[1]{doi: #1}\else
  \providecommand{\doi}{doi: \begingroup \urlstyle{rm}\Url}\fi

\bibitem[Aghajanzadeh et~al.(2026)Aghajanzadeh, Wang, Bagdonaviciute, and
  Forsyth]{aghajanzadeh2026vlms}
Sara Aghajanzadeh, Yingxue Wang, Ieva Bagdonaviciute, and David Forsyth.
\newblock {VLMs} win a systematic evaluation of underwater image
  reconstruction, 2026.

\bibitem[Akkaynak and Treibitz(2018)]{akkaynak2018revised}
Derya Akkaynak and Tali Treibitz.
\newblock A revised underwater image formation model.
\newblock In \emph{CVPR}, 2018.

\bibitem[Akkaynak and Treibitz(2019)]{akkaynak2019seathru}
Derya Akkaynak and Tali Treibitz.
\newblock Sea-thru: A method for removing water from underwater images.
\newblock In \emph{CVPR}, 2019.

\bibitem[Akkaynak et~al.(2017)Akkaynak, Treibitz, Shlesinger, Tamir, Loya, and
  Iluz]{akkaynak2017space}
Derya Akkaynak, Tali Treibitz, Tom Shlesinger, Roni Tamir, Yossi Loya, and
  David Iluz.
\newblock What is the space of attenuation coefficients in underwater computer
  vision?
\newblock In \emph{CVPR}, 2017.

\bibitem[Arenas et~al.(2014)Arenas, Troscianko, and
  Stevens]{arenasColorContrastStability2014}
Lina~Mar{\'i}a Arenas, Jolyon Troscianko, and Martin Stevens.
\newblock Color contrast and stability as key elements for effective warning
  signals.
\newblock \emph{Frontiers in Ecology and Evolution}, 2\penalty0 (25), 2014.

\bibitem[Bar~Nathan et~al.(2024)Bar~Nathan, Levy, Treibitz, and
  Rosenbaum]{barnathan2024osmosis}
Opher Bar~Nathan, Deborah Levy, Tali Treibitz, and Dan Rosenbaum.
\newblock Osmosis: {RGBD} diffusion prior for underwater image restoration.
\newblock In \emph{ECCV}, 2024.

\bibitem[Barnard et~al.(2002)Barnard, Cardei, and Funt]{barnard2002comparison}
Kobus Barnard, Vlad Cardei, and Brian Funt.
\newblock A comparison of computational color constancy algorithms. {I}:
  Methodology and experiments with synthesized data.
\newblock \emph{IEEE TIP}, 11\penalty0 (9):\penalty0 972--984, 2002.

\bibitem[Berman et~al.(2021)Berman, Levy, Avidan, and
  Treibitz]{berman2020squid}
Dana Berman, Deborah Levy, Shai Avidan, and Tali Treibitz.
\newblock Underwater single image color restoration using haze-lines and a new
  quantitative dataset.
\newblock \emph{IEEE TPAMI}, 43\penalty0 (8):\penalty0 2822--2837, 2021.

\bibitem[Blasinski et~al.(2017)Blasinski, Lian, and
  Farrell]{blasinski2017underwater}
Henryk Blasinski, Trisha Lian, and Joyce Farrell.
\newblock Underwater image systems simulation.
\newblock In \emph{Imaging and Applied Optics Congress (OSA)}, 2017.

\bibitem[Boffety et~al.(2012)Boffety, Galland, and Allais]{boffety2012color}
Matthieu Boffety, Fr{\'e}d{\'e}ric Galland, and Anne-Ga{\"e}lle Allais.
\newblock Color image simulation for underwater optics.
\newblock \emph{Applied Optics}, 51\penalty0 (23):\penalty0 5633--5642, 2012.

\bibitem[Finlayson et~al.(1994)Finlayson, Drew, and
  Funt]{finlayson1994diagonal}
Graham~D. Finlayson, Mark~S. Drew, and Brian~V. Funt.
\newblock Color constancy: Generalized diagonal transforms suffice.
\newblock \emph{Journal of the Optical Society of America A}, 11\penalty0
  (11):\penalty0 3011--3019, 1994.

\bibitem[Forsyth(1990)]{forsyth1990novel}
David~A. Forsyth.
\newblock A novel algorithm for color constancy.
\newblock \emph{International Journal of Computer Vision}, 5\penalty0
  (1):\penalty0 5--36, 1990.

\bibitem[Fournier and Forand(1994)]{fournier1994}
Georges~R. Fournier and J.~Luc Forand.
\newblock Analytic phase function for ocean water.
\newblock In \emph{Ocean Optics XII, Proc. SPIE}, pages 194--201, 1994.

\bibitem[Guo et~al.(2023)Guo, Wu, Jin, Han, Zhang, Chai, and
  Li]{guo2023uranker}
Chunle Guo, Ruiqi Wu, Xin Jin, Linghao Han, Weidong Zhang, Zhi Chai, and
  Chongyi Li.
\newblock Underwater ranker: Learn which is better and how to be better.
\newblock \emph{AAAI}, 2023.

\bibitem[Gutierrez et~al.(2008)Gutierrez, Seron, Mu{\~n}oz, and
  Anson]{gutierrez2008ocean}
Diego Gutierrez, Francisco~J. Seron, Adolfo Mu{\~n}oz, and Oscar Anson.
\newblock Visualizing underwater ocean optics.
\newblock \emph{Computer Graphics Forum}, 27\penalty0 (2):\penalty0 547--556,
  2008.

\bibitem[Hordley and Finlayson(2006)]{hordley2006reevaluation}
Steven~D. Hordley and Graham~D. Finlayson.
\newblock Reevaluation of color constancy algorithm performance.
\newblock \emph{JOSA A}, 23\penalty0 (5):\penalty0 1008--1020, 2006.

\bibitem[Hou et~al.(2020)Hou, Zhao, Pan, Yang, Tan, and Li]{hou2020suid}
Guojia Hou, Xin Zhao, Zhenkuan Pan, Huan Yang, Lu Tan, and Jingming Li.
\newblock Benchmarking underwater image enhancement and restoration, and
  beyond.
\newblock \emph{IEEE Access}, 8:\penalty0 122078--122091, 2020.

\bibitem[Islam et~al.(2020)Islam, Xia, and Sattar]{islam2020funie}
Md~Jahidul Islam, Youya Xia, and Junaed Sattar.
\newblock Fast underwater image enhancement for improved visual perception.
\newblock \emph{IEEE Robotics and Automation Letters}, 5\penalty0 (2):\penalty0
  3227--3234, 2020.

\bibitem[Ismiroglou et~al.(2025)Ismiroglou, Pedersen, Bengtson, Aakerberg, and
  Moeslund]{ismiroglou2025seaing}
Vasiliki Ismiroglou, Malte Pedersen, Stefan~H. Bengtson, Andreas Aakerberg, and
  Thomas~B. Moeslund.
\newblock Sea-ing through scattered rays: Revisiting the image formation model
  for realistic underwater image generation.
\newblock In \emph{ICCV Workshops}, 2025.

\bibitem[Jaffe(1990)]{jaffe1990}
Jules~S. Jaffe.
\newblock Computer modeling and the design of optimal underwater imaging
  systems.
\newblock \emph{IEEE Journal of Oceanic Engineering}, 15\penalty0 (2):\penalty0
  101--111, 1990.

\bibitem[Jakob et~al.(2022)Jakob, Speierer, Roussel, Nimier-David, Vicini,
  Zeltner, Nicolet, Crespo, Leroy, and Zhang]{jakob2022mitsuba3}
Wenzel Jakob, S{\'e}bastien Speierer, Nicolas Roussel, Merlin Nimier-David,
  Delio Vicini, Tizian Zeltner, Baptiste Nicolet, Miguel Crespo, Vincent Leroy,
  and Ziyi Zhang.
\newblock Mitsuba 3 renderer, 2022.
\newblock \url{https://mitsuba-renderer.org}.

\bibitem[Jerlov(1976)]{jerlov1976marine}
Nils~Gunnar Jerlov.
\newblock \emph{Marine Optics}.
\newblock Elsevier, 1976.

\bibitem[Kadian et~al.(2020)Kadian, Truong, Gokaslan, Clegg, Wijmans, Lee,
  Savva, Chernova, and Batra]{kadian2020sim2real}
Abhishek Kadian, Joanne Truong, Aaron Gokaslan, Alexander Clegg, Erik Wijmans,
  Stefan Lee, Manolis Savva, Sonia Chernova, and Dhruv Batra.
\newblock {Sim2Real} predictivity: Does evaluation in simulation predict
  real-world performance?
\newblock \emph{IEEE Robotics and Automation Letters}, 5\penalty0 (4):\penalty0
  6670--6677, 2020.

\bibitem[Ke et~al.(2021)Ke, Wang, Wang, Milanfar, and Yang]{ke2021musiq}
Junjie Ke, Qifei Wang, Yilin Wang, Peyman Milanfar, and Feng Yang.
\newblock {MUSIQ}: Multi-scale image quality transformer.
\newblock In \emph{ICCV}, 2021.

\bibitem[Lee et~al.(2026)Lee, Han, Kim, and Yoo]{leeRGBImagebasedDrought2026}
Seong-Ju Lee, Seung-Won Han, Tae-Wan Kim, and Sung-Yung Yoo.
\newblock {{RGB}} image-based drought stress classification of garden plants
  using {{SVM}} model.
\newblock \emph{Scientific Reports}, 16\penalty0 (1):\penalty0 21087, 2026.

\bibitem[Li et~al.(2020{\natexlab{a}})Li, Anwar, and Porikli]{li2020uwcnn}
Chongyi Li, Saeed Anwar, and Fatih Porikli.
\newblock Underwater scene prior inspired deep underwater image and video
  enhancement.
\newblock \emph{Pattern Recognition}, 98:\penalty0 107038, 2020{\natexlab{a}}.

\bibitem[Li et~al.(2020{\natexlab{b}})Li, Guo, Ren, Cong, Hou, Kwong, and
  Tao]{li2020uieb}
Chongyi Li, Chunle Guo, Wenqi Ren, Runmin Cong, Junhui Hou, Sam Kwong, and
  Dacheng Tao.
\newblock An underwater image enhancement benchmark dataset and beyond.
\newblock \emph{IEEE TIP}, 29:\penalty0 4376--4389, 2020{\natexlab{b}}.

\bibitem[Li and Cavallaro(2022)]{li2022limits}
Chau~Yi Li and Andrea Cavallaro.
\newblock On the limits of perceptual quality measures for enhanced underwater
  images.
\newblock In \emph{ICIP}, 2022.

\bibitem[Li et~al.(2018)Li, Skinner, Eustice, and
  Johnson-Roberson]{li2018watergan}
Jie Li, Katherine~A. Skinner, Ryan~M. Eustice, and Matthew Johnson-Roberson.
\newblock {WaterGAN}: Unsupervised generative network to enable real-time color
  correction of monocular underwater images.
\newblock \emph{IEEE Robotics and Automation Letters}, 3\penalty0 (1):\penalty0
  387--394, 2018.

\bibitem[Maddali et~al.(2026)Maddali, Makam, Sundaram, and
  Sundararajan]{maddali2026pisub}
Namritha~Lasyapriya Maddali, Rajini Makam, Suresh Sundaram, and Narasimhan
  Sundararajan.
\newblock $\pi$-{SUB}: A physics-informed synthetic underwater benchmark
  dataset for underwater image enhancement, 2026.

\bibitem[Marshall(2017)]{marshallVisionLackVision2017}
Justin Marshall.
\newblock Vision and lack of vision in the ocean.
\newblock \emph{Current Biology}, 27\penalty0 (11):\penalty0 R494--R502, 2017.

\bibitem[McGlamery(1980)]{mcglamery1980}
B.~L. McGlamery.
\newblock A computer model for underwater camera systems.
\newblock In \emph{Ocean Optics VI, Proc. SPIE}, pages 221--231, 1980.

\bibitem[Mobley(1994)]{mobley1994light}
Curtis~D. Mobley.
\newblock \emph{Light and Water: Radiative Transfer in Natural Waters}.
\newblock Academic Press, 1994.

\bibitem[Monzon et~al.(2024)Monzon, Gutierrez, Akkaynak, and
  Mu{\~n}oz]{monzon2024realtime}
Nestor Monzon, Diego Gutierrez, Derya Akkaynak, and Adolfo Mu{\~n}oz.
\newblock Real-time underwater spectral rendering.
\newblock \emph{Computer Graphics Forum}, 43\penalty0 (2):\penalty0 e15009,
  2024.

\bibitem[Nakath et~al.(2021)Nakath, She, Song, and K{\"o}ser]{nakath2021insitu}
David Nakath, Mengkun She, Yifan Song, and Kevin K{\"o}ser.
\newblock In-situ joint light and medium estimation for underwater color
  restoration.
\newblock In \emph{ICCV Workshops}, 2021.

\bibitem[Nayar and Narasimhan(1999)]{nayarVisionBadWeather1999a}
S.K. Nayar and S.G. Narasimhan.
\newblock Vision in bad weather.
\newblock In \emph{Proceedings of the {{Seventh IEEE International Conference}}
  on {{Computer Vision}}}, pages 820--827 vol.2, Kerkyra, Greece, 1999. IEEE.

\bibitem[Panetta et~al.(2016)Panetta, Gao, and Agaian]{panetta2016uiqm}
Karen Panetta, Chen Gao, and Sos Agaian.
\newblock Human-visual-system-inspired underwater image quality measures.
\newblock \emph{IEEE Journal of Oceanic Engineering}, 41\penalty0 (3):\penalty0
  541--551, 2016.

\bibitem[Peng et~al.(2023)Peng, Zhu, and Bian]{peng2023ushape}
Lintao Peng, Chunli Zhu, and Liheng Bian.
\newblock U-shape transformer for underwater image enhancement.
\newblock \emph{IEEE TIP}, 32:\penalty0 3066--3079, 2023.

\bibitem[Ronneberger et~al.(2015)Ronneberger, Fischer, and
  Brox]{ronneberger2015unet}
Olaf Ronneberger, Philipp Fischer, and Thomas Brox.
\newblock U-net: Convolutional networks for biomedical image segmentation.
\newblock In \emph{Medical Image Computing and Computer-Assisted Intervention
  (MICCAI)}, pages 234--241, 2015.

\bibitem[Sch{\"o}ntag et~al.(2025)Sch{\"o}ntag, Nakath, Fischer, R{\"o}ttgers,
  and K{\"o}ser]{schoentag2025recipes}
Patricia Sch{\"o}ntag, David Nakath, Judith Fischer, R{\"u}diger R{\"o}ttgers,
  and Kevin K{\"o}ser.
\newblock Optical ocean recipes: Creating realistic datasets to facilitate
  underwater vision research, 2025.

\bibitem[Solomatov and Akkaynak(2023)]{solomatov2023camera}
Grigory Solomatov and Derya Akkaynak.
\newblock Camera dataset - {Solomatov} and {Akkaynak} (2023).
\newblock Zenodo, doi:10.5281/zenodo.8314702, 2023.

\bibitem[Solomatov and Akkaynak(2026)]{solomatov2026conditions}
Grigory Solomatov and Derya Akkaynak.
\newblock Conditions for well-posed color recovery in scattering media.
\newblock \emph{arXiv:2605.03837}, 2026.

\bibitem[Solonenko and Mobley(2015)]{solonenko2015jerlov}
Michael~G. Solonenko and Curtis~D. Mobley.
\newblock Inherent optical properties of {J}erlov water types.
\newblock \emph{Applied Optics}, 54\penalty0 (17):\penalty0 5392--5401, 2015.

\bibitem[Wang et~al.(2023)Wang, Chan, and Loy]{wang2023clipiqa}
Jianyi Wang, Kelvin C.~K. Chan, and Chen~Change Loy.
\newblock Exploring {CLIP} for assessing the look and feel of images.
\newblock In \emph{AAAI}, 2023.

\bibitem[{Weta Digital}(2025)]{physlight2025}
{Weta Digital}.
\newblock {PhysLight} camera spectral sensitivity data.
\newblock \url{https://github.com/wetadigital/physlight}, 2025.
\newblock Apache-2.0.

\bibitem[Yang and Sowmya(2015)]{yang2015uciqe}
Miao Yang and Arcot Sowmya.
\newblock An underwater color image quality evaluation metric.
\newblock \emph{IEEE TIP}, 24\penalty0 (12):\penalty0 6062--6071, 2015.

\end{thebibliography}
}

\clearpage
\FloatBarrier
\twocolumn[\centering\Large\textbf{Supplementary Material}\vspace{1em}]
\appendix
\setcounter{section}{0}\setcounter{table}{0}\setcounter{figure}{0}
\renewcommand{\thesection}{S\arabic{section}}
\renewcommand{\thetable}{S\arabic{table}}
\renewcommand{\thefigure}{S\arabic{figure}}
\raggedbottom
\relpenalty=10000
\binoppenalty=10000
\section*{Overview}

This supplement gives the details and additional results that did not
fit in the main paper. Sections, tables and figures here carry the
prefix S, and numbers without it refer to the main paper.

Most of the supplement concerns the central finding of the main
paper: on real color charts, published restoration networks rarely
give more accurate colors than the \emph{raw frame}, the linear camera
image without any restoration, once that frame is white-balanced. Sections S1 to S5 set up this
comparison. Each restored chart patch is compared with the color the
patch has without water, which we take from the nearest photographs of
the same chart, and each network is compared with the raw frame image
by image, with bootstrap confidence intervals and a correction for the
number of comparisons. The same sections report the two scores that the
main tables omit, show that these tests do find a method better when it
really improves color, describe how Sea-thru was run, and explain why
one gain per color channel removes nearly all of the water from the
direct signal. That last point is what makes the white-balanced raw
frame a fair baseline.

A negative result holds only under the conditions in which it was
found, so in Sections S6 to S21 we change one condition at a time and
repeat the comparison. We move to turbid coastal charts and to renders
of murkier water, we replace the gain fitted to the true colors by
gains and white balances that use no knowledge of them, and we let a
tone curve instead of a gain absorb each network's rendering style. We
also give the networks every chance to learn the task: we fine-tune
them on real charts, feed them linear camera input, and retrain them
on our renders. \Cref{tab:ledger} lists, for each of these variants,
how many network--source pairs come out better than the white-balanced
raw frame, and the count stays at a few pairs or none. The same
sections test the renderer's attenuation on real frames, show what
the no-reference quality scores choose, and repeat the protocol of a
concurrent benchmark on our charts. The comparison covers flat charts
in clear to moderately turbid water. It does not cover turbid water at
distance, other scene content, or restorers designed for color from
the start.

Sections S22 to S26 give in full the parts of the main paper that rest
on the renderer: the six hypothesis tests in Section S22, the
validation of the renderer at each site in Section S23, the audit of
PSNR against exact truth in Sections S24 and S26, and the synthesis of
training data in Section S25. With the accompanying code and data
archive we release 20 of our 1000 rendered scenes; the full set will
be released upon publication.

\begin{table}[t]
  \centering
  \small
  \setlength{\tabcolsep}{3pt}
  \begin{tabular*}{\linewidth}{@{}>{\raggedright\arraybackslash}p{0.66\linewidth}@{\extracolsep{\fill}}lr@{}}
    \toprule
    Variant of the comparison & Better & Section\\
    \midrule
    Gray-world raw frame (\cref{tab:nets}) & 3 of 36 & S1\\
    Six white balances, output as it is & 11 of 168 & S1\\
    Same white balance also on the output & 2 of 168 & S1\\
    Held-out $3\times3$ matrix on RGB error & 0 of 36 & S2\\
    Two coastal sites, gray-world raw frame & 0 of 24 & S6\\
    Three gains fitted without truth & $\le$1 of 12 & S11\\
    Gray-patch gain, chromatic patches only & 1 of 36 & S11\\
    Fine-tuned on real charts, held-out source & 0 of 8 & S12\\
    Retrained on linear renders & 0 of 16 & S16\\
    Power or monotone tone curve & none & S20\\
    Fine-tuned on linear renders & 0 of 24 & S21\\
    White balance or matrix before the network & 0 of 8 & S21\\
    Inputs re-exposed so that no patch clips & 1 of 36 & S21\\
    \midrule
    30\,\% restorer, positive control (detected) & 12 of 14 & S3\\
    Offset removal, physical control & 3 of 3 & S3\\
    \bottomrule
  \end{tabular*}
  \caption{In every variant of the comparison, at most a few
  network--source pairs are better than the white-balanced raw frame,
  while both positive controls are detected. A pair is
  better at Holm-adjusted $p<0.05$ or with its 90\,\% interval below
  zero, as defined in each section. The last two rows are the positive
  controls of \cref{sec:s-pos}, a synthetic restorer that moves every
  patch 30\,\% of the way to the truth and offset removal, which the
  same tests find better.}
  \label{tab:ledger}
\end{table}

\section{Protocol, statistics and white balances}
\label{sec:s-protocol}

The benchmark of \cref{sec:bench} scores every restorer against the
true chart colors and tests it against the raw frame, and
\cref{sec:headline} states that other white balances add at most one
network to its ``better'' cells. Under the six white balances we
tried, 11 of 168 network cells are better than the raw frame, and 2 of
168 when the same white balance is also applied to the network output.
Because every later section reuses this protocol, we describe it
before we give that result, and we end with the true chart colors on
which all scores rest and with what we know about their errors.

\paragraph{Sources.} We call each set of chart photographs with its
own camera and its own true colors a \emph{source}. Unless a section
says otherwise, we use three. The Red Sea dive shows one chart plate
in 58 frames, the public SQUID set has 42 images from four
sites, and the five
Sea-thru dives give 121 chart views. Two turbid coastal sources appear
only where we name them. Every source shows DGK color charts, gray and
colored cards made for underwater use. Of the 16 scored DGK patches on the Red Sea
plate, 4 are gray and 12 chromatic, so the per-image median mostly
scores colored patches and not neutrals.

\paragraph{Network input.} Each network receives the 8-bit sRGB
rendering of the linear frame, with one global exposure and no white
balance, at the resolution its release expects. We convert its output
back to linear RGB with the inverse sRGB curve. Sea-thru and
\emph{offset removal}, which subtracts the darkest pixel level of each
channel, work on linear RGB directly. Reti-Diff ran on SQUID at half
resolution because of GPU memory. At full resolution its SQUID
chromaticity difference moves from $+0.79$ to $+0.93$, and the main
table uses the full-resolution value. The networks were trained on
photographs that the camera had already white-balanced, so an input
with a strong cast may lie outside what they have seen. We test this
separately in \cref{sec:s-linear}, where we apply a white balance and a
camera-to-sRGB matrix before the network, re-expose the frames so that
nothing clips, and feed the networks linear input.

\paragraph{Scores.} Our main score is \emph{chromaticity error}, the
Euclidean distance between the rg chromaticities of output and truth,
multiplied by 100; we call its unit an ``rg unit''. RGB error is the
median relative error per channel. A restorer may get the colors right
up to a global cast, and we do not want to count such a cast against
it. Before we compare, we therefore remove the cast with a
\emph{chart-fitted gain}: for each image we fit one gain per channel in
log space to all scored patches but one and apply it to the remaining
patch. Each image then contributes the median over its patches, paired
with the raw frame on the same patches, and a source contributes the
median over its images. The chart-fitted gain is an oracle only in a
limited sense. It is fitted in log RGB on the other patches, while the
score is chromaticity on the scored patch, so a plain white balance
can score lower than the oracle. At SQUID gray world does, with 4.42
against 4.95 (\cref{tab:nets}). The main table also has
\emph{deployable} columns, in which no true color is used at all: the
raw frame is white-balanced by a fixed rule, gray world, and the
network output is scored as it is.

The tables use two kinds of difference. A \emph{paired difference} is
the median over images of the per-image difference between a method
and the raw frame, while a \emph{difference of medians} subtracts the
two source medians. The two need not agree in size, and we always say
which one a number is. Chromaticity is computed in each camera's own
RGB, so an rg unit is not the same color difference for two cameras,
nor in two hue directions of one camera. For this reason we pair every
comparison within one source, and we apply margins such as one unit
within a source and never across sources. We did not convert camera
RGB to a device-independent space such as CIE XYZ, so no number here
is a perceptual color difference.

\paragraph{Intervals and tests.} To say whether a network is better
than the raw frame, we compute a confidence interval for each paired
difference and a test with a correction for the many networks tested
at once. The intervals are 90\,\% bootstrap percentile intervals that
resample images within strata. The strata are plate stretches on the
Red Sea dive, sites at SQUID, and single dives on the five dives.
Frames of one plate or one dive are not independent, so these
intervals describe variation within a source and not across scenes.
Counted in independent scenes, each source is small: the Red Sea
source is one plate of four cards on one dive, SQUID is four sites,
and the Sea-thru source is five dives. For this reason we never pool one source with another, we require a
claim to have the same sign at every source, and we report cells as
counts and never as rates. Where many chart sets exist, as at the
coastal sites, we resample whole sets instead. One-sided $p$-values
for ``better'' and ``worse'' are corrected with Holm's step-down
procedure over the 144 network
comparisons of the gain columns (12 networks $\times$ 4 scores
$\times$ 3 sources), and, for the deployable columns, over all rows and
sources. We call a cell better or worse only at adjusted $p<0.05$.

\begin{figure*}[t]
  \centering
  \includegraphics[width=\linewidth]{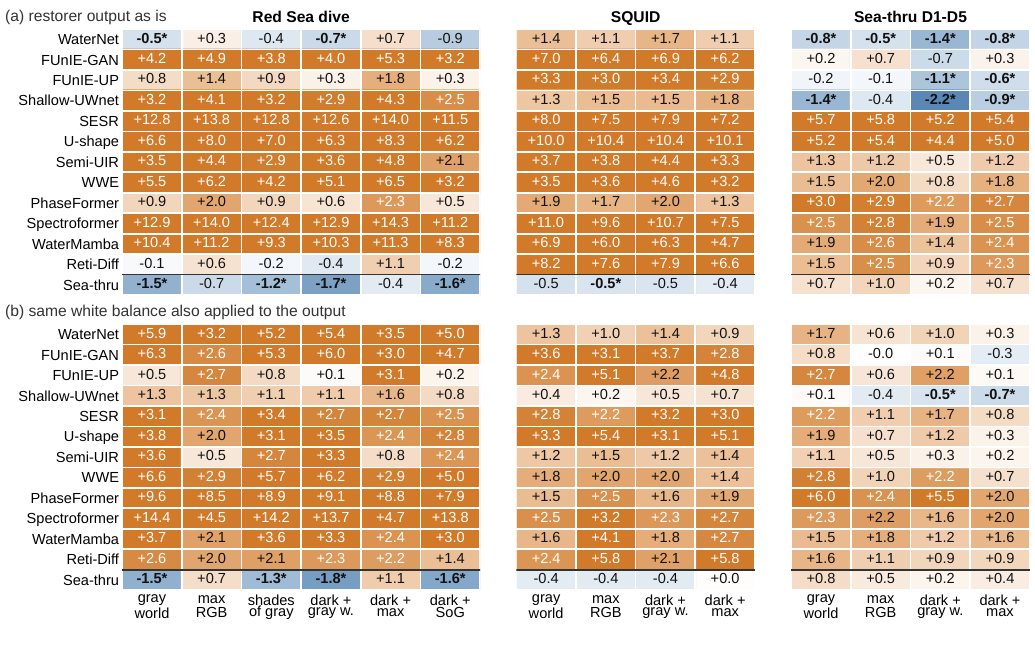}
  \caption{Under every white balance, few network cells are better
  than the white-balanced raw frame: 11 of 168 when the output is
  scored as it is (a), and 2 when the same white balance is also
  applied to it (b). Columns: white balances. Cells: chromaticity error of the
  restorer minus that of the raw frame (rg units, median over images);
  blue is better, orange worse. Bold with $*$: better
  at Holm-adjusted $p<0.05$, one-sided. ``dark +'': darkest pixel level
  subtracted first. The better cells of (a) are all
  WaterNet, Shallow-UWnet or FUnIE-GAN-UP.
  Row labels FUnIE-UP, SESR, WWE and PhaseFormer are FUnIE-GAN-UP,
  Deep SESR, WWE-UIE and Phaseformer of \cref{tab:nets}.
  Sea-thru, with each source's measured range, is described in
  \cref{sec:s-seathru}.}
  \label{fig:s-wb}
\end{figure*}

\paragraph{Other white balances.} \Cref{tab:nets} uses gray world as
the deployable baseline, and a different white balance could change
which networks count as better. In \cref{fig:s-wb} we therefore repeat
the comparison for every white balance of \cref{tab:audit}: gray
world, max-RGB and shades of gray, each also after subtracting the
darkest pixel level. This gives six baselines at the Red Sea dive and
four at SQUID and the five dives, where we did not compute shades of
gray, so there are 14 baseline--source combinations and, with twelve
networks, 168 network cells. With each network's output taken as it
is, 11 of the 168 cells are better and 140 are worse. These 11 are the
cells behind the abstract's count; the gray-world columns alone give
the 3 of 36 of \cref{tab:nets}. The better cells belong to WaterNet
(Red Sea dive, five dives), Shallow-UWnet (five dives) and, under the
two baselines with the darkest pixel level subtracted, FUnIE-GAN-UP on
the five dives, which is the one network the other white balances add.
At SQUID none of 48 cells is better. When the same white balance is
also applied to the network output (panel b), 2 of 168 cells are
better, both Shallow-UWnet on the five dives.

\paragraph{Other error measures.} The outcome does not depend on the choice of the rg
distance. $\Delta E_{00}$ at truth lightness (\cref{sec:s-vlms}) gives
the same counts. We also scored the angle between restored and true
camera RGB after the same gain, which is the usual error in color
constancy. At SQUID offset removal ties the raw frame in RGB error and
is better in angle, $5.23^\circ$ against $7.20^\circ$. Semi-UIR and
WaterNet, which tie the raw frame in rg distance, score a lower angle:
$3.03^\circ$ and $3.10^\circ$ against $3.37^\circ$ on the Red Sea dive,
and $6.71^\circ$ and $6.65^\circ$ against $7.20^\circ$ at SQUID.
FUnIE-GAN-UP goes the other way, being better than the raw frame in
RGB error and worse in angle, at $4.85^\circ$. We did not compute
intervals or Holm tests for the angle.

\paragraph{The true chart colors.} The truth for each DGK patch is its
in-situ effective reflectance in linear camera RGB, that is, the patch
as this camera sees it under the local light, with the water path as
short as the data allow. On the Red Sea plate we take, for each card
and session, the median ratio $\rho$ of patch to white in the nearest
frames ($<1$\,m) of the same dive, and remove the chart's black level,
\begin{equation*}
  t=\frac{\rho-\rho_{\rm black}}{1-\rho_{\rm black}}.
\end{equation*}
The white and black patches set this scale and are not scored. The
truth uses only the photographs, never the \emph{twin}, our rendered
copy of the same dive. We build the truth of
the other two sources the same way from the released images. At SQUID
it comes from the 12 charts at 1--2\,m, the nearest the set has, all
at one of the four sites. On the five dives it comes from the charts
within 1\,m on the first dive, pooled because the same card type
appears in every dive.

As the truth comes from photographs taken through water, we first
check that it describes the chart and not the imaging conditions. For
the four gray patches we measure the ladder
\begin{equation*}
  \frac{I_p-I_{\rm black}}{I_{\rm white}-I_{\rm black}}
  = 0.56,\ 0.41,\ 0.27,\ 0.15,
\end{equation*}
and it stays constant from 0.4 to 11.5\,m within $\pm0.01$, while
backscatter grows from 8\,\% to 100\,\% of the white signal and the
card shrinks about 25 times in the image. Glare or scatter would make
the ladder drift with range, and it does not. These grays are about
80, 70, 59 and 46 in CIE $L^*$, the even steps one expects of a gray
card.

The cards were also measured in the lab with a spectrometer (Ocean
Insight QE Pro) under two protocols, once with the whole chart measured
ten times over and once with each patch measured ten times in a row.
These lab spectra do not match the photographs, and the mismatch is not
a simple scale. Put through the camera curves, the lab grays are 4 to
30 times darker than the in-situ ladder. For a patch sold as light gray
this gives $L^*$ values of 41, 25, 15 and 5, and the gap grows with
darkness, so that the lab grays follow roughly the in-situ ladder
raised to the power 2.4 in one protocol and 3.2 in the other. A unit
error, such as percent read as fraction, cannot cause this, because the
ladder is a ratio to the white patch and a common scale cancels. A
separate scale per patch cannot explain it either. After such a scale
the grays agree in chromaticity within 2.4--3.1 rg units in the
whole-chart protocol, but the red, magenta, dark red and orange patches
still differ by 28--42. Why the lab grays are this dark remains open.
We read the mismatch as a nonlinearity or a reference error in the lab
measurement, but we have not traced it. A linearized product
photograph of the card gives 0.45, 0.30, 0.19 and 0.10, close to the
in-situ ladder. Neither the truth nor the renderer's camera RGB depends
on the lab levels, because the truth comes from the photographs and
the renderer takes only the spectral shape from the lab spectra.

\paragraph{What the gain absorbs.} The truth is a ratio to the white
patch of the same card, so the color of the light cancels in it. The
scored output is camera RGB, which still contains the light color, the
exposure and whatever the water left in it. The chart-fitted gain maps
that output onto the truth, and in the deployable columns the white
balance has to do the same job. Neither changes the truth. The truth
frames at 1\,m still pass through water. In Red Sea water a
per-channel gain maps the attenuated direct signal to the water-free
one with 0.5\,\% error at 2\,m, as the spectral model of
\cref{sec:null} shows, and the black-level step removes the
backscatter. To that accuracy, the water left in a near-frame truth is
one more gain per channel.

\paragraph{Known errors of the truth.} The truth assumes an ideal
black, and it changes with the light. The first gray reads 0.48 in the
two sessions with five times brighter ambient light and 0.56 in the
others, and the four physical cards differ by 5--10\,\%, which is why
we build the truth per card and per session. Without the black-level
step, a truth from near frames would favor the raw frame by
construction, because at 1--4\,m the raw frame is nearly the same
image. Some truth frames are also scored. In the two coastal sets of
\cref{sec:s-coastal} the truth charts are left out of scoring, and no
network is better at either site. In the three benchmark sources we
did not rescore with the truth frames removed, and we did not build a
separate truth for each SQUID site. Two facts limit how much this can
matter. At SQUID, three of the four sites share no image with the
truth, and none of the 48 SQUID cells of \cref{fig:s-wb} is better.
Where overlap exists it favors the raw frame, which at short range is
close to the image the truth came from. To see how far such a bias
could go, we built a per-dive truth on the five dives from each dive's
nearest quarter of charts, which favors the raw frame on purpose. The
outcome does not change. Offset removal gains 3.8 RGB-error
points\ci{-6.0}{-1.5}, and the networks lose 3.1 to 11.4 points, none
with its interval below zero.

\paragraph{Chart spectra in the renderer.} The renderer, unlike the truth, needs a full
reflectance spectrum for each patch, and three camera channels cannot
determine one. We therefore take the shape from the lab spectrum of
each patch and scale it per camera channel, blended over wavelength
with the camera curves, until its camera RGB equals the in-situ value
from the Red Sea frames at 0.4--2\,m. The black patch is set to its
fitted 5.2\,\% of white. In camera RGB the twin's chart is thus fixed
by the in-situ values, and only the spectral detail within each
channel comes from the lab measurement. The lab shapes may carry the
same error as the lab levels, so we treat that detail as not
validated. Claims about other sensors would need a new measurement,
and every validation in \cref{sec:validfull} is a test in camera RGB.

The validation also has a second caveat. It scores held-out frames at
other ranges and other sites, but at the Red Sea dive the near frames
at 0.4--2\,m that set the spectra show the same chart that the
validation tests, so the two are not independent. The SQUID and
Southeast Asia A fits reuse these Red Sea spectra, because we have no
lab spectra of the cards used there. Water, light and gains are fitted
at those sites, but the chart is not, and part of the remaining SQUID
error may therefore come from the chart rather than the water.

\section{Held-out color matrix and brightness order}
\label{sec:s-h3}

\Cref{tab:nets} shows two of the four scores behind the 144 network
Holm comparisons. \Cref{tab:s-h3} gives the other two: RGB error
after a held-out $3\times3$ matrix, and Kendall $\tau$ over patch pairs
on brightness. A matrix can undo more than a gain can, so this score
gives the networks more room to recover the colors. Even so, under the
matrix 29 of 36 network--source pairs are significantly worse than the
raw frame under its per-channel gain, and none is better. The few
positive cells are in brightness order, where WaterNet, Semi-UIR and
Reti-Diff raise Kendall $\tau$ slightly on the Red Sea dive and on
SQUID. On the five Sea-thru dives every network lowers it.

\begin{figure*}[t]
  \centering
  \includegraphics[width=0.86\linewidth]{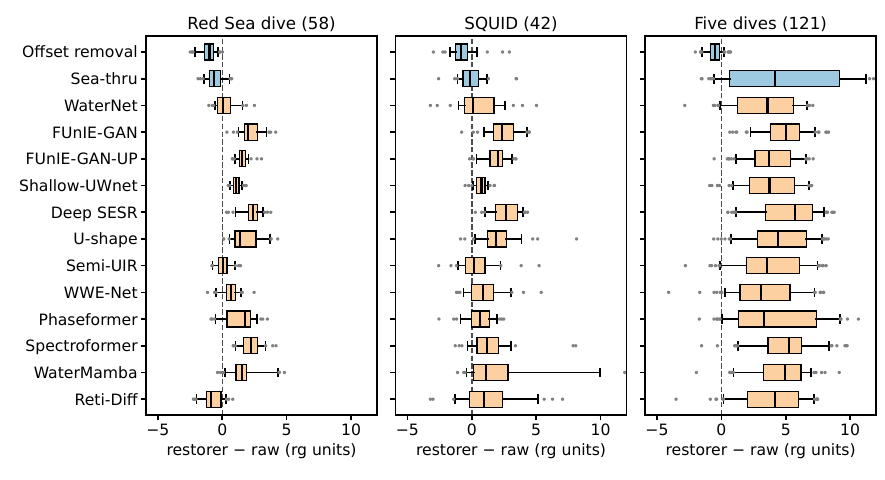}
  \caption{Only offset removal has its box below zero at all three
  sources. Per-image chromaticity of each restorer minus that of the
  raw frame on the same patches, chart-fitted gain (rg units, negative
  is better). Box: quartiles and median; whiskers: 5th and 95th
  percentiles; dots: remaining images. Blue: the two physics controls,
  offset removal and Sea-thru (plate range on the Red Sea dive, stereo
  range at SQUID, released range on the five dives). Number of images
  in the panel titles. The panel label ``WWE-Net'' is WWE-UIE of
  \cref{tab:nets}.}
  \label{fig:s-perimage}
\end{figure*}

A median can hide a network that wins on many images and loses badly
on a few. \Cref{fig:s-perimage} therefore shows the per-image paired
differences behind the chromaticity column of \cref{tab:nets} under
the chart-fitted gain. The medians are the main-table values, for
example Reti-Diff $-0.91$ and offset removal $-0.99$ on the Red Sea
dive. On the Red Sea dive and at SQUID, WaterNet, Semi-UIR and
Reti-Diff straddle zero, and the other networks lie mostly on the worse
side. On the five dives every network is worse than the raw frame on
most images, and so is Sea-thru with the released range. Offset
removal is the only row whose box lies below zero at all three
sources.

\begin{table*}[t]
  \centering
  \small
  \begin{tabular}{@{}lrrr@{\hspace{8pt}}rrr@{}}
\toprule
 & \multicolumn{3}{c}{Held-out 3$\times$3 (points)} & \multicolumn{3}{c}{Kendall $\tau$ of brightness}\\
\cmidrule(lr){2-4}\cmidrule(l){5-7}
 & Red Sea & SQUID & Dives & Red Sea & SQUID & Dives\\
\midrule
Deep SESR & +4.28$^{\downarrow}$ & +9.08$^{\downarrow}$ & +10.39$^{\downarrow}$ & $-$0.022$^{\downarrow}$ & +0.005 & $-$0.103$^{\downarrow}$\\
FUnIE-GAN & +5.03$^{\downarrow}$ & +11.50$^{\downarrow}$ & +16.87$^{\downarrow}$ & $-$0.010 & $-$0.051$^{\downarrow}$ & $-$0.162$^{\downarrow}$\\
FUnIE-GAN-UP & +2.01$^{\downarrow}$ & +8.20$^{\downarrow}$ & +12.99$^{\downarrow}$ & $-$0.005 & $-$0.018 & $-$0.132$^{\downarrow}$\\
Phaseformer & $-$0.62 & +5.03$^{\downarrow}$ & +11.11$^{\downarrow}$ & $-$0.000 & +0.021 & $-$0.118$^{\downarrow}$\\
Reti-Diff & +1.06 & +1.20 & +9.02$^{\downarrow}$ & \textbf{+0.012}$^{\uparrow}$ & \textbf{+0.066}$^{\uparrow}$ & $-$0.074$^{\downarrow}$\\
Semi-UIR & $-$0.21 & +4.57 & +6.35$^{\downarrow}$ & \textbf{+0.006}$^{\uparrow}$ & \textbf{+0.068}$^{\uparrow}$ & $-$0.059$^{\downarrow}$\\
Shallow-UWnet & +5.80$^{\downarrow}$ & +10.21$^{\downarrow}$ & +13.70$^{\downarrow}$ & $-$0.001 & $-$0.010 & $-$0.088$^{\downarrow}$\\
Spectroformer & +0.70$^{\downarrow}$ & +6.99$^{\downarrow}$ & +11.52$^{\downarrow}$ & $-$0.026$^{\downarrow}$ & +0.013 & $-$0.147$^{\downarrow}$\\
U-shape & +3.46$^{\downarrow}$ & +15.42$^{\downarrow}$ & +20.13$^{\downarrow}$ & $-$0.058$^{\downarrow}$ & $-$0.135$^{\downarrow}$ & $-$0.250$^{\downarrow}$\\
WaterMamba & +0.63 & +7.33$^{\downarrow}$ & +12.06$^{\downarrow}$ & $-$0.007 & $-$0.008 & $-$0.132$^{\downarrow}$\\
WaterNet & $-$0.69 & +5.93$^{\downarrow}$ & +9.11$^{\downarrow}$ & \textbf{+0.006}$^{\uparrow}$ & \textbf{+0.028}$^{\uparrow}$ & $-$0.074$^{\downarrow}$\\
WWE-UIE & +1.01$^{\downarrow}$ & +6.92$^{\downarrow}$ & +14.15$^{\downarrow}$ & $-$0.018$^{\downarrow}$ & $-$0.002 & $-$0.191$^{\downarrow}$\\
\bottomrule
\end{tabular}

  \caption{The two scores not shown in \cref{tab:nets}. Under the
  held-out matrix no network is better than the raw frame, and on the
  five dives every network is worse on both scores. Cells: network
  minus raw frame. $\downarrow$: significantly worse, bold with
  $\uparrow$: significantly better (Holm-adjusted $p<0.05$). Left: RGB error after a $3\times3$ matrix fitted on
  held-out patches of the output (negative is better), compared with the
  raw frame under its per-channel gain. Right: change in Kendall $\tau$
  between output and truth brightness order (positive is better).}
  \label{tab:s-h3}
\end{table*}

\section{Positive controls}
\label{sec:s-pos}

\Cref{sec:fair} claims that the benchmark can reward a real
improvement. A test that finds no network better than the raw frame is
informative only if it would find a better method when one exists, and
ours does: a synthetic restorer that moves every patch 30\,\% of the
way to the truth is detected in 12 of 14 baseline--source
combinations. We built two synthetic restorers from the raw
frame, both acting on the chart patches directly. The first multiplies
each patch by the gain that best maps the image to its own truth and
adds 2\,\% lognormal noise, so it removes the cast and nothing else.
The second takes that output and moves every patch 30\,\% of the way
to the truth in log space, with the same noise.

Under the chart-fitted gain the cast remover is invisible by
construction, because every row already receives that gain, and its
difference from the raw frame is at most 0.2 units. Under one gain per
site it is detected at SQUID, and against the raw frame with no gain it
is detected at every source. We tested the 30\,\% restorer against each
of the white-balanced baselines of \cref{sec:fair}, six at the Red
Sea dive and four at each of the other two sources, with the same
bootstrap and Holm correction as the networks. It is detected as better
in 12 of these 14 combinations of baseline and source. Offset removal
is a physical positive control. It is better than the raw frame
at all three sources ($-0.51$ to $-0.99$ units), and in the coastal
sets of \cref{sec:s-coastal} it is better on 6 of 6 occasions. A
network that moved the colors 30\,\% of the way to the truth would
therefore have been counted as better.

\section{Sea-thru as run}
\label{sec:s-seathru}

In \cref{sec:bench} we run Sea-thru~\cite{akkaynak2019seathru} with
default settings and measured range, and it beats the gray-world raw
frame by the widest margin only on the Red Sea dive, the one source
where range is measured on the chart plate itself. Since that result
could depend on how the method was run, we give the details here. We
ran the Sea-thru authors' own MATLAB code with its default backscatter
fit and the same settings at every source, and we did not tune it per
source or per dive. Only the range map changes between sources. On the
Red Sea dive it is the metric range of the chart plate, at SQUID the
stereo range released with the set, and on the five Sea-thru dives the
structure-from-motion range released with those dives. This is the
Sea-thru row of every table and figure. Sea-thru normalizes each
output by design, so its absolute level is not comparable with the
other rows, and we score only its chromaticity and brightness order.

Away from the plate, Sea-thru does less well. On the five dives, with
their released range, it is worse than the gray-world raw frame. At
SQUID, with stereo range, it is better than the raw frame under one of
the four deployable white balances (max-RGB, $-0.5$ units,
\cref{fig:s-wb}a) and not different under the other three. When the
abstract says that only Sea-thru beats the white-balanced raw frame,
it means that Sea-thru is the only published restorer that beats it by
a wide margin, on the one source with measured plate range. Three
network cells of \cref{tab:nets} are also better, by smaller
margins: WaterNet on the Red Sea dive and the five dives, and
Shallow-UWnet on the five dives. Offset removal beats the raw frame at
all three sources, but we count it as a control and not as a restorer,
because it removes exactly the offset that a per-channel gain cannot.

To see how much of this depends on the range map, we also ran two
variants that keep the code and change only one input. With a relative
monocular range from Depth Anything V2 in place of the plate range,
Sea-thru still improves the Red Sea chromaticity, by 0.47 against 0.65
with plate range. On the five dives, a range threshold of 0.1\,m in
the code instead of the 0.01\,m used everywhere else makes Sea-thru
worse there (RGB error $+5.1$ against $+3.8$ points over the raw
frame). Neither variant changes the pattern above.

Under H4 the main paper also reports that Sea-thru's error halves on
renders without forward scatter. In the 1000 renders its chromaticity
error is 3.98 units with the forward term present and 1.53 without.
We form the image without the forward term from the rendered
backscatter of the same scene plus the direct signal
\begin{equation*}
  D = L\,e^{-cz},
\end{equation*}
computed from the rendered water-free radiance $L$. This image follows
Sea-thru's own image model, with one attenuation per band, so part of
the drop is built in, and the 1.53 is Sea-thru on data that obey its
assumptions. The drop measures what the forward term costs a method
that omits it, and by itself it says nothing about real water. We did
not test a Sea-thru variant with a range-dependent attenuation fitted
to the full render.

\section{The per-channel baseline}
\label{sec:null}

H2 (\cref{tab:hyp}) states that removing the water from the direct
signal is close to one gain per channel, so that a white-balanced raw
frame is a fair baseline and offset removal a fair positive control.
If a gain did much less than remove the water, giving it to every row
would make the benchmark unfair to the restorers. In a spectral model
of Red Sea water, one gain per channel leaves 0.5\,\% error at 2\,m and
1.6\,\% at 10\,m. The test of the same question on real frames
belongs to H2 and is given with it in \cref{sec:hypfull}.

\begin{figure}[t]
  \centering
  \includegraphics[width=\linewidth]{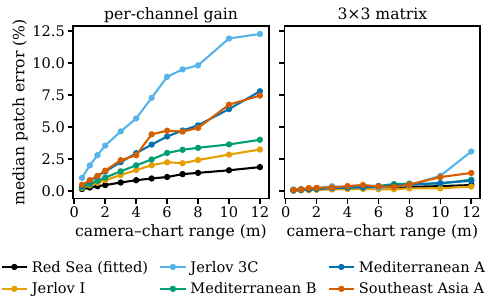}
  \caption{One gain per channel removes the water from the direct
  signal to within a few percent at every site water. Median patch
  error of mapping the camera RGB of the
  attenuated direct signal to that of the water-free signal, with a
  per-channel gain (left) and a full $3\times3$ matrix (right), versus
  range; light 5\,m below the surface. Spectral single-path model with
  measured camera curves. Only the turbid control water, which is
  not one of our sites, departs.}
  \label{fig:null}
\end{figure}

The model is a spectral single-path model, which needs no renders and
isolates the direct signal. It uses the measured Sony A7C\,II curves,
the in-situ chart reflectances and 101 reef spectra, the Red Sea
surface light 5\,m below the surface, and waters fitted to the Red Sea
and SQUID sites. We add Jerlov
types~\cite{jerlov1976marine,solonenko2015jerlov}, with the turbid type
3C as a control. For the attenuated direct signal $D=J\,e^{-cz}$ we fit
the map from the camera RGB of $D$ to that of $J$ over the chart
patches and report the median patch error (\cref{fig:null}).

In Red Sea water the per-channel map leaves 0.5, 1.1 and 1.6\,\% at 2,
6 and 10\,m, and 0.7, 1.9 and 2.8\,\% when each patch is left out of
the fit. A full $3\times3$ map, also left out, leaves 0.2, 0.4 and
0.7\,\%. In the two SQUID Mediterranean waters the per-channel error is
1.0--1.5\,\% at 2\,m and 3.6--6.4\,\% at 10\,m. Only the turbid control
is far from diagonal (3.5, 8.9 and 11.9\,\%). With $a+b_b$ in place of
$c$, the slowest attenuation forward scatter can produce, the Red Sea
error at 10\,m rises from 1.6 to 2.6\,\%. On chromaticity, the
per-channel error of the direct signal stays below 1.1 rg units at
4\,m in all six Jerlov I--III and coastal 1C--5C waters. These
residuals are small next to the real errors in \cref{tab:nets}, which
are 15--36\,\%, so a restorer that removes the water should beat the
raw frame by far more than the gain accounts for.

Backscatter behaves differently. It is an offset, and unless it is
removed no per-channel map fits. On the full signal in Red Sea water
the error is 14\,\% at 10\,m, and 1.7\,\% once one offset per channel
is allowed. This is why we use offset removal as the positive control.
All numbers in this section come from the spectral model, not from
photographs.

\section{Two turbid coastal chart sets}
\label{sec:s-coastal}

The main paper benchmarks clear to moderately turbid water and states
that no turbid site is benchmarked (\cref{sec:bench}), because all of
our turbid charts are close to the camera. Two coastal sites,
Southeast Asia B (68 images, 6 chart sets on 4 days) and Florida B
(247 images, 7 sets on 2 occasions), have in-situ DGK truth, but every
chart is 0.4--3.3\,m from the camera. As they test near range only, we
keep them out of \cref{tab:nets}. The training study of
\cref{sec:trainfull} uses them as its ``coastal pool''.

With the same protocol and twelve networks, no network beats the raw
frame on chromaticity at either site, under the chart-fitted gain or
under any of five deployable gains (set-level cluster bootstrap,
Holm), and at least 5 of 12 networks are worse under every rule.
Against the raw frame under gray world, with no gain on either side,
0 of 12 are better at either site. Over the 13 sets the best network,
Reti-Diff, changes chromaticity by $-0.20$ units and is better on 7 of
13 sets. Offset removal is better at both sites ($-0.60$ and $-0.88$)
and on 6 of 6 occasions (sign test $p=0.03$). The coastal result
agrees with the benchmark, but with charts this close it says nothing
about turbid water at distance.

\section{Six render waters: where the baseline result ends}
\label{sec:s-waters}

\Cref{sec:bench} limits the benchmark to clear and moderately turbid
water. Our real charts do not reach turbid water at distance, so we use
renders to find where the result stops holding. We rendered the Red
Sea chart plate with Mitsuba~3~\cite{jakob2022mitsuba3} in Jerlov I, II
and III~\cite{jerlov1976marine,solonenko2015jerlov} and coastal 1C, 3C
and 5C. Each water has 58 plate views at 0.9--4\,m, 10\,m below the
surface, rendered with the measured camera curves and one
Fournier--Forand phase function~\cite{fournier1994}. The renders follow
the full radiative transfer equation, but they are still renders of
chosen waters. We scored 15 rows, the twelve networks, gray world,
offset removal and Sea-thru with true range, with the protocol of
\cref{sec:s-protocol}.

The raw chromaticity error after the gain rises only from 0.65 in
Jerlov I to 4.23 in coastal 5C, while RGB error rises from 7.8 to
41.5\,\%. In Jerlov I no row beats the raw frame, which reproduces the
real result. Rows win only within 2\,m in scattering water, by
0.1--0.8 units. In 11 of 12 water--range cells they win exactly where
an oracle gain plus offset beats the plain gain, so what the rows gain
in turbid water is the removal of backscatter. Over all views only
offset removal in Jerlov II survives Holm. The benchmark conclusion
should not be carried to near-range turbid water, where a network that
learns to subtract the backscatter can help (\cref{sec:s-offsetnet}).

\section{Image attenuation on the real chart}
\label{sec:s-ceff}

H3 and H4 (\cref{tab:hyp}) rest on the renderer's forward scatter,
so we checked it on real frames. Backscatter would confound a direct
measurement of attenuation, and we therefore use an observable in which
it cancels, the attenuation of the chart's direct signal,
\begin{equation*}
  -\frac{\mathrm{d}}{\mathrm{d}z}\ln\left(I_{\rm white}-I_{\rm black}\right).
\end{equation*}
We
measured it on 485 real Red Sea frames and on a twin of the same plate
rendered at 16 ranges from 1 to 12\,m. The two agree at 3--8\,m, on a
slope about 30\,\% below $c$, and disagree beyond 8\,m and at
1--3\,m. We take the three range bins in turn.

\paragraph{Agreement at 3--8\,m.} In the green channel the twin gives
0.133, 0.138, 0.130 and 0.152\,m$^{-1}$ in the 1--3, 3--5, 5--8 and
8--12\,m bins, and the real frames give 0.068, 0.138, 0.131 and
0.108\,m$^{-1}$. For comparison, the band-averaged beam attenuation is
0.192\,m$^{-1}$. Wide bands alone, without forward scatter, would bring
the slope down to 0.172, and forward scatter brings it further to
0.135. At 3--8\,m real frames and twin therefore agree on a slope about
30\,\% below $c$, and the gap to $c$ is the forward scatter that H3 and
H4 depend on.

\paragraph{Disagreement beyond 8\,m.} Beyond 8\,m the real slope falls
(0.108\ci{0.096}{0.121}) and the twin's does not
(0.152\ci{0.143}{0.160}). We looked for the cause in the data and
ruled out four candidates. Range error is too small, since the measured
jitter of 1.5\,\% lowers the slope by at most 0.007\,m$^{-1}$. Camera
settings do not matter, since one offset per shutter and ISO group
leaves the slope unchanged. Neither drift within a swim leg nor mixing
of legs explains it, because each leg alone gives
0.07--0.11\,m$^{-1}$. What remains is the light. It changes at the
chart during the swim, and the open water beside the chart varies by up
to 1.6$\times$ between frames at the same range. We think this is the
cause, but the data do not establish it. A fit with chart position in
the frame (vignetting) and chart tilt as covariates finds the real slope
flat beyond 5\,m (0.110\,m$^{-1}$ at 5--8\,m, 0.106\ci{0.093}{0.121} at
8--11.6\,m), so frame geometry explains part of the fall but not the
gap to the twin. The path radiance in the same frames keeps growing out
to 11\,m with a local attenuation of 0.13--0.20\,m$^{-1}$, so the water
is not clearer far out. The fall is nearly the same in R, G and B, and
the channel differences agree with the twin at every range. The twin
thus reproduces how color changes with range but not how brightness
does, as in H1 and the validation (\cref{sec:validfull}).

\paragraph{Disagreement at 1--3\,m.} At 1--3\,m the real slope is half
the twin's (0.068\ci{0.052}{0.082}). We did not investigate this bin,
whose frames include near-clipped whites and a mix of 1.5--3\,m views.
The true chart colors come from frames in this range
(\cref{sec:s-protocol}), but they do not depend on this slope. Each truth
value is a ratio of patch to white on the same card in the same frame,
after the black level is removed, so a common loss of direct signal
cancels, and the gray ladder built this way stays constant from 0.4 to
11.5\,m.

\paragraph{Phase function.} The share of forward scatter also depends
on where ``direct'' ends and on the phase function. For one chart
rendered in Jerlov IB water, with a beam attenuation of
0.125\,m$^{-1}$ in green, the
apparent attenuation is 0.078\,m$^{-1}$ with a Fournier--Forand
backscatter ratio $B_p=0.005$ and 0.097\,m$^{-1}$ with $B_p=0.030$. This
0.019\,m$^{-1}$ span is resolved at about 8 standard errors, and a
small-angle model matches both renders within 1.7\,\%. On the Red Sea
frames $B_p$ is constrained only to 0.003--0.012. We computed the share
of H4 at the fitted phase function and did not re-render at others.

\section{How firm the H1 split is}
\label{sec:s-h1audit}

The abstract and H1 report that waters within 2\,\% of the best cost
agree on chromaticity within 1.2\,\% (\cref{sec:hypfull}). This
``chromaticity spread'' is not in rg units. It is the largest relative
error, in percent, of a channel share $c/(R+G+B)$ between a kept water
and the best one. The number comes from one plate under one criterion,
so we refitted it with a second implementation and varied the
criterion to see how much it depends on either. Under every criterion
we tried on the Red Sea frames the spread stays at 0.9--2.1\,\%,
unless the tolerance is as large as the model misfit or the near
charts are left out of the fit.

We first checked the fit itself. A second implementation, written
separately, refitted all 675 candidate waters on the Red Sea frames.
Since both fit the same waters to the same frames with the same cost,
two correct implementations should rank the waters almost identically,
and a real disagreement would point to a bug. The Spearman correlation
between the two rankings is 0.9999. The second code
reproduces the 2\,\% row (\cref{tab:s-h1}), with level $-0.2$ to
$+10.5$\,\%. Its 2\,\% set has 18 waters where the first
implementation, which the main paper reports, has 17, because one
water sits at the 2\,\% edge.

We then varied the criterion. Adding 563 waters outside the grid
finds none that fits better, but widens the set to 49 waters and the
spread to 2.1\,\%. Keeping every water that a frame bootstrap cannot
tell from the best gives 0.9--2.1\,\%. The spread grows to 8.7\,\%
only when we allow a tolerance as large as the model misfit itself
(7\,\%). The test can also fail. A control fitted only on charts
beyond 5\,m spreads 5--12\,\%. At the SQUID sites the spread is
4.1\,\% at Mediterranean B, which has near charts, and 17\,\% at
Mediterranean A, which has none (\cref{sec:hypfull}). The 1.2\,\%
figure therefore holds for one plate at one site under the 2\,\%
criterion. The ordering it supports, in which chromaticity and
brightness order are recovered before level, holds under every
criterion we tried.

\begin{table}[t]
  \centering
  \footnotesize
  \setlength{\tabcolsep}{2pt}
  \begin{tabular*}{\linewidth}{@{\extracolsep{\fill}}lcccc@{}}
    \toprule
    criterion & waters & chrom. & order & level \\
    \midrule
    2\,\% of best cost (main) & 17 & 1.2 & 99.3 & $-1$..$+11$ \\
    same, second code & 18 & 1.13 & 99.3 & $-0.2$..$+10.5$ \\
    plus 563 off-grid waters & 49 & 2.1 & -- & -- \\
    frame bootstrap & -- & 0.9--2.1 & 99.3--100 & $-3$..$+12$ \\
    ranked on held-out frames & -- & 1.1 & -- & -- \\
    misfit-sized tolerance & 1222 & 8.7 & 92.8 & $-35$..$+23$ \\
    \midrule
    control: charts beyond 5\,m & -- & 5--12 & -- & -- \\
    Mediterranean B, 2\,\% of best & 3 & 4.1 & -- & $-21$..$0$ \\
    \bottomrule
  \end{tabular*}
  \caption{On the Red Sea frames the chromaticity spread stays within
  0.9--2.1\,\% under every criterion except the misfit-sized tolerance
  and the control without near charts. Rows: the H1 split under each
  criterion for an indistinguishable water, on the Red Sea dive unless
  stated. Waters: size of the kept
  set. Chrom.: chromaticity spread across the kept waters (\%). Order:
  share of patch-pair brightness orders kept (\%). Level: spread of the
  restored absolute brightness (\%). The misfit-sized tolerance keeps
  every water within the model misfit (0.07 in log cost) of the best.
  Frame bootstrap keeps a water if, over resampled frames, it is not
  significantly worse than the best. --: not computed for that
  criterion.}
  \label{tab:s-h1}
\end{table}

\section{No-reference scores and recent papers}
\label{sec:s-metrics}

In \cref{sec:metrics} we state that UIQM, UCIQE and three learned
scores pick outputs worse than no correction at three or four of the
four real sources, and that none of 13 recent papers reports a chart
error against truth. Of 20 score--source cells, the five scores pick
worse colors than no correction in 18, and the literature count comes
from reading the metric tables of the 13 papers.

A practitioner uses a no-reference score to choose among outputs, so
we test each score by what it chooses. We computed each score on the
same 8-bit outputs that were scored on the charts: UIQM and UCIQE with
our implementation, MUSIQ~\cite{ke2021musiq} with KonIQ weights, and
CLIP-IQA~\cite{wang2023clipiqa}, URanker~\cite{guo2023uranker} and
NIQE from pyiqa. For each image, a score picks one output among the
twelve networks, Sea-thru, offset removal and the raw frame, and we
score the pick with the chart-fitted gain of \cref{sec:scores}. The
fourth source is a coastal sweep at Southeast Asia A. Its truth comes
from the nearest charts of the same sweep, so we give its column less
weight.

\begin{figure*}[t]
  \centering
  \includegraphics[width=0.78\textwidth]{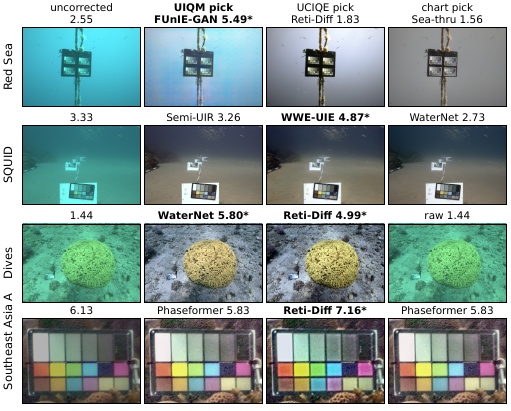}
  \caption{UIQM and UCIQE pick outputs with worse chart colors than
  the uncorrected frame; over all images UIQM does so at three of the
  four sources and UCIQE at all four (\cref{tab:s-pick}). Rows: one
  frame per source. Columns:
  uncorrected, UIQM's pick, UCIQE's pick, and the pick with the lowest
  chart error, each with its own per-channel gain as in scoring. The
  number is the chart chromaticity error; an asterisk marks a pick
  worse than uncorrected.}
  \label{fig:pick}
\end{figure*}

\Cref{tab:s-pick} gives the change against no correction. UIQM and
URanker are worse at three sources and tie or gain at Southeast Asia A,
while UCIQE, MUSIQ and CLIP-IQA are worse at all four. NIQE, which we
do not count in the main text, stays within 0.35 of no correction at
every source, because its picks barely change the colors, so it
neither supports nor contradicts the claim. Picking by the true colors
gains $-0.88$, $-0.88$, $-0.07$ and $-1.83$, so there is color to gain
that the scores leave unused. Without any gain the picks are also worse
than gray world on most images (UIQM 7.51 against 3.69 on the Red Sea
dive, 9.61 against 4.42 on SQUID). We judge each score by what it
picks rather than by its correlation with chromaticity, because the correlation between a score and
chromaticity changes sign between sites (UIQM $+0.34$ on the Red Sea
dive, $-0.37$ on SQUID). \Cref{fig:pick} shows one frame per source.

\begin{table}[t]
  \centering
  \small
  \setlength{\tabcolsep}{4pt}
  \begin{tabular}{@{}lrrrr@{}}
    \toprule
    score & Red Sea & SQUID & Dives & SE Asia A\\
    \midrule
    UIQM & $+2.23$ & $+0.54$ & $+3.85$ & $0.00$\\
    UCIQE & $+0.72$ & $+0.87$ & $+3.95$ & $+1.04$\\
    MUSIQ & $+0.13$ & $+0.08$ & $+3.26$ & $+2.57$\\
    CLIP-IQA & $+0.52$ & $+2.51$ & $+3.58$ & $+1.58$\\
    URanker & $+0.10$ & $+0.91$ & $+3.77$ & $-0.32$\\
    \midrule
    NIQE & $+0.06$ & $+0.02$ & $+0.35$ & $-0.15$\\
    true colors & $-0.88$ & $-0.88$ & $-0.07$ & $-1.83$\\
    \bottomrule
  \end{tabular}
  \caption{The five no-reference scores in the top block pick worse
  colors than no correction in 18 of 20 cells; the pick by the true
  colors shows how much was available. Cells: chromaticity of the
  per-image pick minus no correction (rg units, median over images,
  chart-fitted gain; positive is worse).}
  \label{tab:s-pick}
\end{table}

\paragraph{Literature sample.} We read the metric tables of 13
underwater restoration papers from 2023--2025 (Phaseformer,
Spectroformer, WaterMamba, Reti-Diff, Semi-UIR, PUGAN, URanker, CPDM,
UW-DiffPhys, ICDT, PADM, RD-UIE, O-Mamba). PSNR with SSIM or MSE
appears in all 13, UIQM in 12, UCIQE in 7 and a learned no-reference
score in 4. None reports a chart, chromaticity or CIEDE2000 error
against measured truth. Seven of the 13 are arXiv versions whose final
venue we did not check, and the sample is not exhaustive.

\section{Gains that use no truth}
\label{sec:s-gains}

The main table gives every row a gain fitted to the true chart colors
(\cref{sec:scores}), and the result could depend on this oracle.
We therefore replaced it, for every row alike, by three gains that use no
truth from the scored image: one gain per site fitted on the other
images, the gain of the image's own gray patches, and gray world.
Under each of these gains at most 1 of 12 networks beats the raw
frame per source (Holm), and 5 to 12 of 12 are worse at the Red Sea
dive, SQUID and the five dives.

The raw frame needs some gain for this comparison to be fair. With no gain at all, every row,
gray world included, beats the raw frame by 20--28 units, because the
raw frame is about 30 units from truth. This is why the deployable
comparison of \cref{sec:s-protocol} uses a white-balanced raw frame.
Sea-thru keeps its pattern under every gain: better on the Red Sea dive
with plate range, worse on the five dives.

The gray-patch gain also answers a second question, whether the
result rests on the neutral patches. The gain is fitted on the image's
four gray patches and the score uses only the 12 chromatic patches, so no scored patch is gray
and none enters its own correction. One network is better at the Red
Sea dive and 10 worse, none of 12 is better at SQUID (5 worse), and
none at the five dives (12 worse).

\section{Networks fine-tuned on real charts}
\label{sec:s-realft}

The networks of \cref{tab:nets} were trained for appearance, so
they may simply have never been asked to get chart colors right. To give
them that chance, we fine-tuned WaterNet and Phaseformer with a
chart-color loss on real frames from other sources and tested them on
a held-out source. Scored as median RGB error after the per-channel
gain, the held-out cells give two ties, SQUID for both networks and
the Red Sea dive for Phaseformer, and six cells worse than raw. On the
Red Sea dive, for example, WaterNet reaches 24.6 against 16.6\,\%
($+7.4$\ci{6.5}{8.3}). Chromaticity is worse or tied in every held-out
cell. When train and test share the site, with a random half of the
frames of every set used for training, both networks do beat raw, by
$-4.4$ and $-3.6$\,\% on the Red Sea dive. The architectures can
therefore fit a site's colors, but what they learn does not transfer
to another site. We ran this test once, with one seed.

\section{Backscatter removal in turbid water}
\label{sec:s-offsetnet}

In the renders of \cref{sec:s-waters}, restorers beat the raw frame
only where backscatter is strong. Backscatter adds roughly the same
amount of light to every pixel at a given range, so it acts as an
offset on each channel, and offset removal subtracts it with a fixed
rule, the darkest pixel level. If backscatter is what the networks
miss, a restorer that learns how much to subtract should win in turbid
water. To test this on real charts, we trained small restorers that
predict an offset, subtract it and then apply a gain. The predicted
offset is either one value per image, a function of range, or a value
per pixel. We trained with the chart-color loss of
\cref{sec:s-realft}, left one of five real sources out at a time, and
used three seeds. At the two turbid coastal sources these restorers
beat offset removal, with 3.08 against 4.87 units at Southeast Asia B
and 4.95 against 8.08 at Florida B, and the 90\,\% cluster intervals
exclude zero at both. On the clear Red Sea sources they never beat it,
since one offset per image already removes the veil there.

\section{Camera curves at the SQUID sites}
\label{sec:s-curves}

The fits at the two SQUID sites leave more error than the Red Sea
fits, and in the per-site validation of \cref{sec:validfull} we state
that the camera curves are not the cause. The SQUID fits use the measured Nikon D810
curves~\cite{physlight2025}. If the curves were responsible, changing
them should change the error, so we refitted each site twice with only
the curves changed. The first swap uses an independent D810 estimate
from chart photographs~\cite{solomatov2023camera}. The second uses the
Sony A7C\,II curves of the Red Sea dive, a camera we know to be wrong.

The error hardly moves. On the held-out far charts of Mediterranean B
(46 cards), the median $|\ln(\text{real}/\text{model})|$ of the level
is 0.161 with the measured curves, 0.156 with the estimated ones and
0.159 with the wrong ones. At Mediterranean A (19 cards) it is 0.135,
0.134 and 0.135. Error relative to the white patch moves by up to
0.037, and not toward the measured curves. The refitted water simply
absorbs the change of curves. This is one more reason to read the
fitted water parameters as values consistent with the charts rather
than as measured optical properties. We did not compute chromaticity
in rg units for this swap.

\section{Aghajanzadeh et al.\ on real charts}
\label{sec:s-vlms}

In \cref{sec:headline} we report that the protocol
of~\cite{aghajanzadeh2026vlms} reproduces its published result on our
charts and reverses once the raw frame is white-balanced by gray world.
The baseline decides the outcome, because almost all of the raw
frame's error is a global cast that any white balance removes.

Their score is $\Delta E_{00}$ between output and truth with the truth
lightness substituted, with no gain and with the raw frame as it is as
the reference. We follow their pipeline for the conversion: output and
truth are sRGB-encoded with camera RGB treated as sRGB primaries, then
converted to CIELAB, and the truth $L^*$ replaces the output's before
$\Delta E_{00}$ is computed. Because lightness is replaced, the score
measures mostly hue and chroma, which makes it close in spirit to our
chromaticity error. Treating camera RGB as sRGB is not a colorimetric
conversion, so these $\Delta E_{00}$ values are not perceptual color
differences either. We use them only to reproduce the protocol and to
count better and worse pairs, as we do with rg units. We scored the twelve networks this way on 536 real
chart images from five sites: the three benchmark sources and two coastal
sources. Network inputs are 8-bit frames re-exposed so that no chart
patch saturates. A network--site pair is better or worse when the
90\,\% site-cluster bootstrap interval of the paired difference
excludes zero. \Cref{fig:decomp} gives the counts.

Against the raw frame, networks are better in all 60 pairs, both on
their $\Delta E_{00}$ and on our chromaticity score, so the two
metrics agree. Against the raw frame with a gray-world white
balance, and still no gain, 4 pairs are better and 39 worse on
$\Delta E_{00}$, and 3 better and 42 worse on chromaticity. With the same
chart-fitted gain on both sides, 4 are better and 38 worse on
$\Delta E_{00}$, 3 and 38 on chromaticity. The baseline explains the
reversal, since with no gain the raw frame is about 30 rg units from
truth. Their benchmark has no white-balanced
row, and its quantitative table scores rendered water, which we did
not rescore. Real SQUID
images appear there only qualitatively, and in those prompts the
image editors received the true color chart as a reference image.
Their $\Delta E_{00}$ is also computed only on frames whose chart a
detector finds after restoration, so failed restorations leave the
mean; we score every frame with a valid chart.

\begin{figure*}[t]
  \centering
  \includegraphics[width=0.82\linewidth]{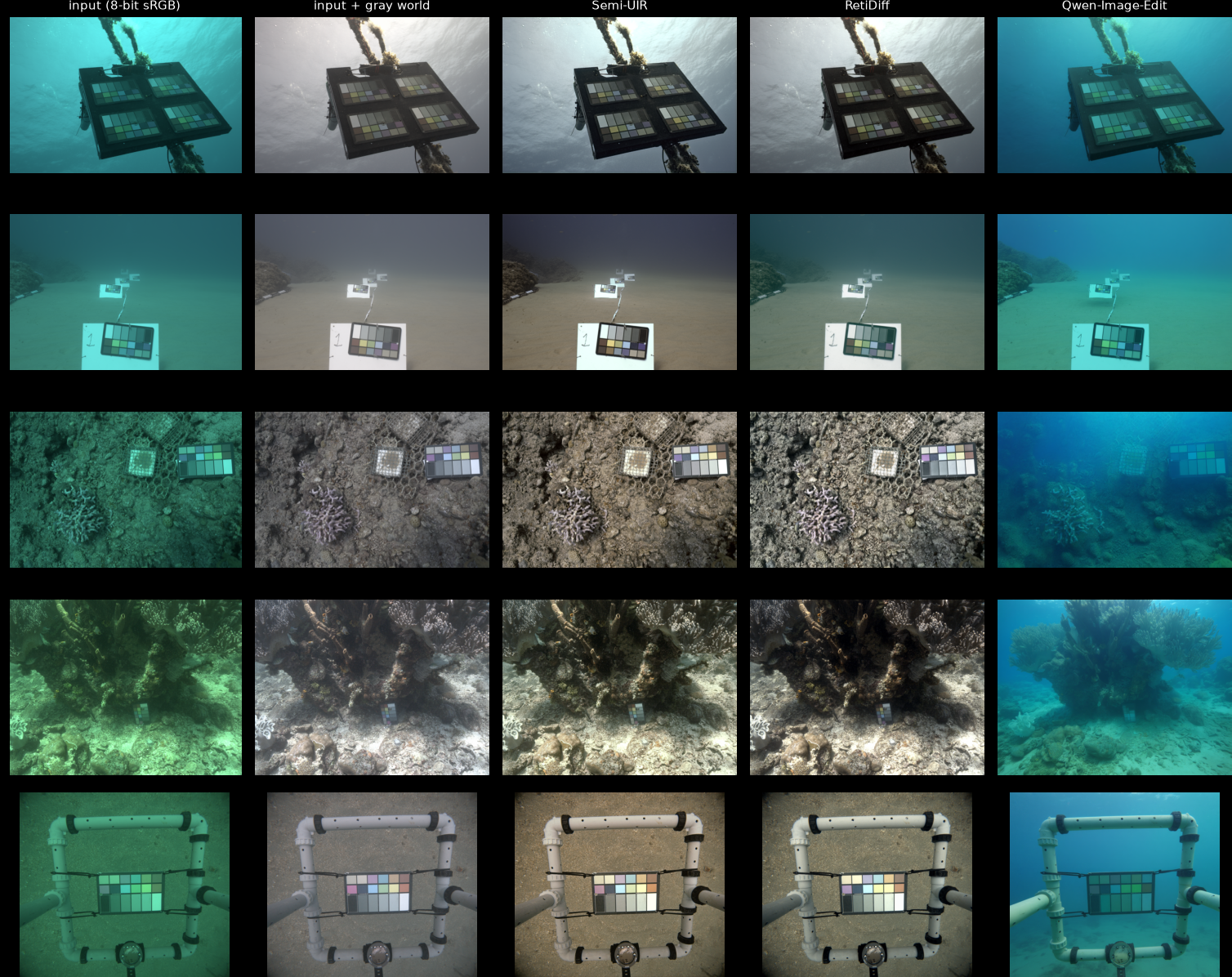}
  \caption{The networks remove the cast about as gray world does,
  while the open image editor deepens it and redraws the scene. One
  registered frame per site, as each method outputs it, with no gain. Columns: 8-bit network input, the same with gray world,
  two of the twelve networks, and the open image editor with the
  restoration prompt of~\cite{aghajanzadeh2026vlms}. Rows: Red Sea
  dive, SQUID, the five Sea-thru dives, Southeast Asia B, Florida B;
  chart distance 0.4--1.4\,m.}
  \label{fig:s-editor}
\end{figure*}

\begin{figure}[t]
  \centering
  \includegraphics[width=\linewidth]{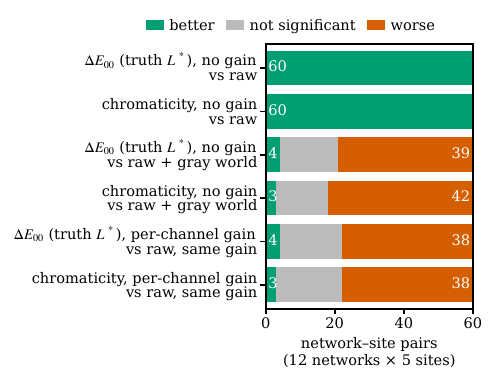}
  \caption{Under the protocol of~\cite{aghajanzadeh2026vlms} the
  networks win only against the frame with its cast left in. Bars: of
  the 60 network--site pairs (twelve networks, five sites), how many
  are better, not significantly different, or worse than each baseline
  (90\,\% site-cluster bootstrap).}
  \label{fig:decomp}
\end{figure}

\paragraph{An open image editor.} The image editors that
\cite{aghajanzadeh2026vlms} found best are not among our twelve
networks. We ran one open-weights editor, Qwen-Image-Edit, with their
restoration prompt and no chart reference, on 68 frames over the five
sites, with one seed. It redraws 30 of them so heavily that they no
longer register, and leaving those unscored favors the editor. On the
38 that register it is worse
than the gray-world raw frame at every site, by 13--15 $\Delta E_{00}$
and 27--29 rg units. It deepens the cast: the frame-mean R/G falls in
67 of 68 outputs (\cref{fig:s-editor}). The commercial editors were not
run.

\section{Two restorers retrained from scratch}
\label{sec:s-retrain}

Retrained on our linear renders with the recipe of our own U-Net,
WaterNet and Phaseformer remain worse than the raw frame in all 16
cells. The linear-input control of \cref{sec:fair} only fine-tunes
published networks, and fine-tuning keeps what they learned from their
original data, so here we go further and retrain two of them, WaterNet and Phaseformer, on exactly
the recipe that makes the U-Net of \cref{sec:train} transfer. They see the same
463 linear renders, predict per-pixel chromaticity through a softmax
head, and use the same angular loss and augmentation. Only the
architecture changes. Each is trained from scratch and from the
official weights, with three seeds each.
\Cref{tab:s-retrain} gives the result: all 16 cells are worse than the
raw frame, 13 with the interval above zero, while the U-Net on the
same data is better at three of four sources. Against the raw frame
under gray world, with each output also under gray world, every arm is
worse at every source.

The comparison is not equal in one respect. The two architectures
ran 5k steps and the U-Net 20k, because WaterNet is slow. To see
whether the shorter schedule explains the gap, we trained a U-Net
with the same recipe for 5k steps (one seed). It scores 1.75 on the Red Sea dive, 3.80 at SQUID and 3.63 on the five
dives, against 1.44--1.58, 3.55--3.78 and 2.78--2.98 at 20k. At 5k steps
it still beats the raw frame on the Red Sea dive and at SQUID, where
every retrained published arm is worse. On held-out renders at step 5k
the angular error is 1.66--1.76$^\circ$ for Phaseformer from scratch
and 1.66--2.15$^\circ$ for the U-Net, so Phaseformer fits the renders
as well and still loses on real charts. Reti-Diff and U-shape were not
retrained.

\begin{table}[t]
  \centering
  \small
  \setlength{\tabcolsep}{2.5pt}
  \begin{tabular}{@{}lrrrr@{}}
    \toprule
    & Red Sea & SQUID & Coastal & Dives \\
    \midrule
    WaterNet, scratch & $+0.83$ & $+0.20$ & $+0.66$ & $+1.71$ \\
    WaterNet, weights & $+0.31$ & $+0.33$ & $+0.72$ & $+2.61$ \\
    Phaseformer, scratch & $+0.71$ & $+0.62$ & $+1.52$ & $+4.76$ \\
    Phaseformer, weights & $+1.89$ & $+0.49$ & $+0.59$ & $+4.95$ \\
    \midrule
    U-Net, renders & $-0.75$ & $-0.95$ & $-1.49$ & $+0.40$ \\
    \bottomrule
  \end{tabular}
  \caption{Retrained on the U-Net's recipe, WaterNet and Phaseformer
  are worse than the raw frame in all 16 cells. Cells: chromaticity
  change from the raw frame after retraining on linear renders (rg
  units, negative is better, mean of three seeds).
  Red Sea 58, SQUID 42, coastal 315, five dives 121 images. Raw: 2.42,
  4.95, 7.03, 2.66.}
  \label{tab:s-retrain}
\end{table}

\section{Why renders alone do not rank restorers}
\label{sec:s-simbench}

The main paper ranks restorers only on real charts and never on render
scores (\cref{sec:test}, H5), because a benchmark scored on renders
alone, without matching each render to a real frame, ranks the
restorers differently from the real charts.

On render views of Red Sea water, 11 of 13 rows beat no correction.
Most of that gain was denoising, which a score averaged over each
patch rewards. Once we removed the Monte Carlo noise from the inputs,
3 of 13 rows beat no correction, close to the 2--3 of 9 shared rows on
real charts. The order of the methods still did not transfer. Only 5 of
64 sim-versus-real Kendall $\tau$ values lie beyond the 90\,\%
permutation null, against 6.4 expected by chance, and Sea-thru was
worst on renders and best on real charts. The rank agreement of H5
therefore holds only for frame-matched twins, rendered in a water
fitted at the same site and matched view by view to real frames
(\cref{sec:s-multi}).

\section{Which physics in the renders transfers}
\label{sec:s-fsoff}

\Cref{sec:train} reports that training renders without forward
scatter lose 45--72\,\% of their gain over the raw frame. That number
comes from an ablation that changes only the training images, and the
arm behind it also removes render noise, so the number belongs to both
changes together.

To find which part of the renders carries the training signal, we
kept network, target, loss, schedule, scenes, truth and range fixed
and changed only the input images. Each arm takes one step from the
full render toward per-channel Beer--Lambert synthesis. The
forward-scatter-off arm is a spectral single-scattering image with the
same beam attenuation $c(\lambda)$, spectra, camera and rendered water
radiance as the full render, but without the light that the objects
send forward through the water. Because this image is computed and
not path traced, it also lacks the full render's Monte Carlo noise.

With forward scatter off, the error on real charts rises from 1.49 to
2.07 on the Red Sea dive, from 3.62 to 4.59 at SQUID and from 4.96 to
5.90 on the coastal pool. The paired differences are $+0.55$, $+0.75$
and $+0.82$, all with 90\,\% intervals above zero over three seeds,
and together they amount to 45--72\,\% of the gain over the raw
frame.

To see whether the missing noise explains this loss, we put it back.
With the full render's Monte Carlo noise and backscatter level imposed
on the forward-scatter-off images, the arm loses all of its gain
(2.45, 4.97, 6.96). If noise were the missing ingredient, adding it
back should have moved the arm toward the full render, but it moved
the arm further away. This control is not clean either, because it
multiplies the full render's relative noise onto a different image
and so changes more than one factor. The data show that the
single-scattering image transfers worse than the path-traced one, and
forward scatter is the most likely reason. They do not isolate forward
scatter from every other difference between the two image models, because we did not run a path-traced
re-render with the forward peak of the phase function removed.

The other arms, all listed in \cref{tab:s-fsoff}, separate two
smaller factors. Swapping spectral for wideband attenuation with the
true water changes the error by $-0.15$, $+0.18$ and $+0.36$. These
are paired differences, so they need not match the table, and since
they have no consistent sign, band integration contributes little. A
realistic water and backscatter prior matters more ($+0.64$ Red Sea,
$+0.80$ coastal). On held-out renders the matched forward-scatter-off
net is nearly as good as the full one (1.15 against 1.12), while on
real charts it gains nothing, so an evaluation on renders alone would
miss the difference. RGB error after the held-out gain stays within 0.02 of raw
for every arm and source. We had planned a gain-invariant loss as the
main one, but it did worse than the angular loss on every source, so we report the angular
loss.

\begin{table}[h]
  \centering
  \small
  \setlength{\tabcolsep}{3pt}
  \begin{tabular}{@{}lrrrr@{}}
    \toprule
    arm & Red Sea & SQUID & Coastal & Five dives \\
    \midrule
    raw frame & 2.42 & 4.95 & 7.03 & 2.66 \\
    full spectral render & 1.49 & 3.62 & 4.96 & 2.90 \\
    forward scatter off & 2.07 & 4.59 & 5.90 & 4.31 \\
    \quad + noise & 2.55 & 5.03 & 6.35 & 3.88 \\
    \quad + noise, backscatter & 2.45 & 4.97 & 6.96 & 3.88 \\
    wideband, true water & 1.87 & 4.80 & 6.02 & 3.58 \\
    Jerlov RGB, random veil & 2.68 & 4.66 & 7.80 & 3.82 \\
    \bottomrule
  \end{tabular}
  \caption{On the first three sources each step away from the full
  render raises the error; on the five dives every arm is above the raw
  frame. Chromaticity error on real charts (rg$\times100$, median;
  58, 42, 315 and 121 images) of one U-Net trained on each version of
  the 463 training images, mean of three seeds. Only the input images
  differ.}
  \label{tab:s-fsoff}
\end{table}

\section{Equivalence at the coastal sites}
\label{sec:s-tost}

The benchmark of \cref{sec:headline} finds the networks not better
than the raw frame. Not better is a weaker statement than equal, and
to say how close to equal the networks are we need an equivalence
test. Such a test needs many independent chart
sets, and we have them only at the two coastal sites of
\cref{sec:s-coastal}. We ran two one-sided tests with a margin of
$\pm1$ unit and cluster 90\,\% intervals over chart sets.

At this margin no network is equivalent to the raw frame at Southeast
Asia B, and only WaterNet is at Florida B. This says more about the
data than about the networks, because with 80\,\% power the smallest
margin a test could show is 2.5 units at Southeast Asia B and 2.0 at
Florida B.
What the data do show is that the best networks gain no more than about
1--2 units and that the five worst are worse. They cannot certify
equivalence at one unit.

\section{A tone curve instead of a gain}
\label{sec:s-tone}

\Cref{sec:fair} reports that with a power or free monotone curve per
channel no network beats the raw frame, and that the raw frame with a
power curve (1.26) beats every network under any curve. Networks apply
image-dependent tone curves, which a per-channel gain cannot undo, so a
network could lose under the gain only because of its tone curve. To
test this, we fitted three per-channel maps from output to truth for
every row, the raw frame included, on the chart patches of each image
with the scored patch left out. The three maps are a gain, a power
curve $y=g\,x^{\gamma}$ with gain and exponent, and a free monotone
(isotonic) curve. Scores follow the protocol of \cref{sec:s-protocol}: rg distance
$\times100$, the median per image and then over images, with a 90\,\%
cluster bootstrap by image.

\begin{table}[h]
  \centering\small\setlength{\tabcolsep}{3pt}
  \begin{tabular}{@{}lrrr@{}}
    \toprule
    Red Sea dive (58 images) & gain & power & monotone \\
    \midrule
    raw frame & 2.42 & 1.26 & 2.70 \\
    offset removal (dark pixel) & 1.33 & 1.13 & 2.70 \\
    Sea-thru, plate range & 1.74 & 1.19 & 1.81 \\
    Reti-Diff & 1.65 & 1.52 & 2.75 \\
    best other network & 2.40 & 2.52 & 3.35 \\
    \midrule
    SQUID raw / best network & 4.95 / 5.27 & 4.77 / 5.00 & 5.55 / 5.79 \\
    Five dives raw & 2.66 & 2.02 & 2.80 \\
    \bottomrule
  \end{tabular}
  \caption{Under the power curve no network comes below the raw
  frame's 1.26. Cells: chromaticity error (rg units, median) under
  three per-channel maps from output to truth.}
  \label{tab:s-tone}
\end{table}

No network beats the raw frame under the power or the monotone curve at
any of the three sources. Reti-Diff, the one network that beats raw
under the gain on the Red Sea dive ($-0.91$\ci{-1.07}{-0.40}), loses
under the power curve ($+0.15$\ci{0.07}{0.26}). The raw frame with a
power curve beats every network under every map on the Red Sea dive.
The rows that still win are physical: offset removal under the gain at
all three sources and under the power curve on the Red Sea dive and
the five dives, and Sea-thru with plate range on the Red
Sea dive under all three maps. The gain column reproduces
\cref{tab:nets} exactly. The free monotone curve scores worse
than the gain for every row, the raw frame included (2.70 against
2.42). It is fitted per channel to the few patches of one chart with the
scored patch left out, so it probably overfits them. Even so, its
column shows no network ahead of the raw frame.

One number in the main text needs a note. The ``best 1.65'' of
\cref{sec:fair} is the best network under the gain (Reti-Diff). The
lowest network value under any of the three maps is lower: the same
network reaches 1.52 under the power curve. Both are above 1.26, so
the main-paper sentence holds with 1.52 as the best network value.

\section{Published restorers on linear input}
\label{sec:s-linear}

The main paper reports that four networks fine-tuned on linear
renders with a chromaticity loss stay worse than the raw frame on the
real Red Sea charts (3.0--4.9 against 2.4 units, \cref{sec:fair}).
Published networks were trained on 8-bit sRGB photographs with targets
chosen for appearance, so their failure on real charts could be a
matter of input domain or target alone, and fine-tuning on linear
renders with a color target removes both. We fine-tuned four networks from
their official weights. Three, WaterNet, Semi-UIR and U-shape, are in
\cref{tab:nets}, and the fourth, CLUIE-Net, is not among the twelve
benchmarked networks. They were trained
on linear camera-RGB renders of the Cubes and Spheres scenes
(\cref{sec:trainfull}), made with the Sony A7C\,II curves, with the
same chromaticity target, softmax head and per-pixel angular loss as the
U-Net of \cref{sec:train}, for 4200\,s each on one GPU. On renders in
held-out water types the median chromaticity angle drops from
4.79$^\circ$ for the raw frame to 2.22, 1.86, 2.12 and 2.96$^\circ$.

On the 58 real Red Sea chart frames the result is the opposite
(\cref{tab:s-linear}), and what the networks learned on renders does
not carry over. With the per-channel gain of the main benchmark
every fine-tuned network is worse than the raw frame, with every 90\,\%
interval of the paired difference above zero. Against the six
deployable white-balance baselines, with the same white balance applied to
the network output, 20 of 24 cells are worse and 4 are ties; none is
better. The first column of \cref{tab:s-linear} is a second arm, the
official weights fed linear input without fine-tuning. It is much worse still (4.5 to
12.5), so the input domain matters, but fixing it does not make these
networks beat the raw frame. Full retraining is in \cref{sec:s-retrain}.

\begin{table}[h]
  \centering
  \small
  \setlength{\tabcolsep}{3pt}
  \begin{tabular}{lccc}
    \toprule
    network & official, linear & fine-tuned & fine-tuned $-$ raw \\
    \midrule
    WaterNet  & 5.49  & 3.03 & $+0.74$\ci{0.58}{0.92} \\
    CLUIE-Net & 12.50 & 3.22 & $+0.81$\ci{0.73}{0.91} \\
    Semi-UIR  & 5.41  & 3.50 & $+1.25$\ci{1.16}{1.34} \\
    U-shape   & 4.54  & 4.89 & $+2.30$\ci{2.23}{2.45} \\
    \bottomrule
  \end{tabular}
  \caption{Fine-tuned on linear renders, every network stays worse
  than the raw frame (2.42). Chromaticity error (rg $\times100$, median
  over 58 real Red Sea chart frames, per-channel gain). Official, linear: official weights, no fine-tuning.
  Fine-tuned: after fine-tuning on linear renders. Positive differences in the last column are
  losses. Intervals: 90\,\% bootstrap over frames.}
  \label{tab:s-linear}
\end{table}

\paragraph{White balance before the network.} Our input keeps the
underwater cast and the camera primaries (\cref{sec:s-protocol}),
while the networks were trained on balanced sRGB photographs. To close
this gap, we ran eight of the networks on the 58 Red Sea frames with
four inputs: the paper's input, gray world applied first,
shades of gray ($p=6$) applied first, and gray world followed by a
camera-to-sRGB $3\times3$ matrix built from the measured Sony A7C\,II
curves. The
matrix and the white balance were undone on the output, so every row is
scored in camera RGB against the same truth. Under the chart-fitted gain
(RGB error, raw frame 17.0\,\%), no network beats the raw frame with any
input. The best network moves from $-0.3$\ci{-0.8}{+0.6} points with
the paper's input to between $-0.0$ and $+0.4$ points with a balanced
input, and six of eight are worse with every input; U-shape is $+7.4$
points worse with the matrix. The 8-bit encoding alone costs 0.4 to 1.0
points. Without any truth-fitted gain, scored as the angle to truth,
gray world is at 5.2$^\circ$ and shades of gray at 4.3$^\circ$. One
network, WaterNet, is better than gray world, by 0.3 to 0.9$^\circ$ with
the paper's input and with the matrix input, and no network is better
than shades of gray by more than its own interval. A balanced input
therefore does not change the result: on these charts the best network
does about as well as a single white balance.

\paragraph{Inputs without clipping.} A network cannot restore a patch
that is already clipped in its input, and the exposure of the 8-bit
input saturates part of the bright patches: 11\,\% on the Red Sea
dive, 5\,\% at SQUID and 47\,\% on the five dives. When we rerun with
inputs re-exposed so that no chart patch clips, 1 of 36 network--source pairs is better than
the raw frame on chromaticity and 30 are worse, the counts of the
chart-fitted-gain columns of \cref{tab:nets};
the one better pair is again Reti-Diff on the Red Sea dive ($-0.43$,
against $-0.91$). In the two coastal sets of \cref{sec:s-coastal}, 0 of
24 pairs are better. The balanced-input test covers eight networks
on one source; the re-exposure test covers all twelve on all
sources.

\section{The six hypothesis tests in full}
\label{sec:hypfull}

In \cref{tab:hyp} each of the six hypotheses takes one line: H1 is
partly supported, H5 depends on the site, and H2, H3, H4 and H6 are
rejected. Here each test has its setup, its numbers and, where we have
one, its check on real charts. We state each hypothesis as an
assumption that current practice makes or that would undermine our
protocol, so ``rejected'' means that the evidence goes against that
assumption.

\begin{figure*}[t]
  \centering
  \includegraphics[width=\linewidth]{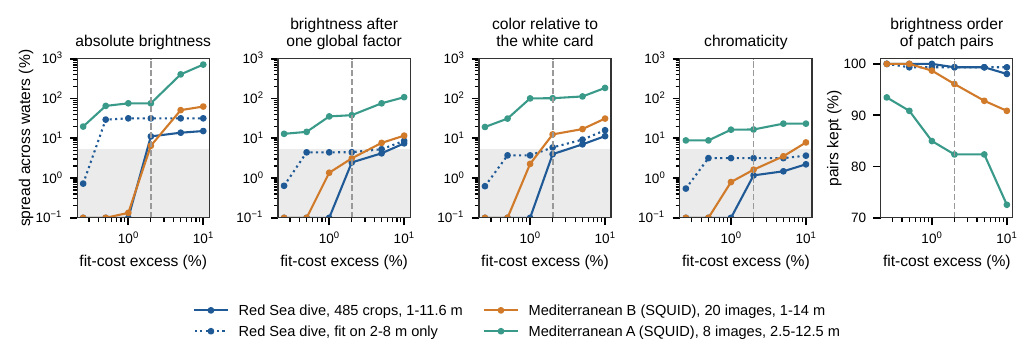}
  \caption{H1 on real charts: at the 2\,\% criterion the Red Sea dive
  fixes chromaticity and brightness order but not absolute brightness.
  For each allowed excess over the best fit
  cost (horizontal), the spread of the restored chart across all waters
  that explain the photographs that well; paints, light and gains
  refitted per water. Left to right: absolute brightness, brightness
  after one global factor, color relative to white, chromaticity (\%),
  and the share of patch-pair brightness orders kept. Solid blue: Red
  Sea dive; dotted blue: the same dive fitted on 2--8\,m only (the
  no-near-range control); orange and green: two SQUID sites. Gray band:
  below 5\,\%; dashed line: the 2\,\% criterion. At that line the solid
  blue curve lies inside the band for chromaticity, above it for
  absolute brightness, and keeps 99.3\,\% of orders.}
  \label{fig:ladder}
\end{figure*}
\paragraph{H1: One photograph determines each object's restored color,
brightness included.} A restorer outputs camera RGB, which we compare
with the light each object would send with the water removed, its
\emph{inherent radiance}. Reflectance is out of reach from the start,
because one image cannot separate light from reflectance, the scale ambiguity of color
constancy~\cite{forsyth1990novel,finlayson1994diagonal}. Whether
inherent radiance is fixed is a different question, because a
different water also changes the light that reaches each object and so
couples the two unknowns. We count an alternative only if its inherent radiance differs from truth
while its underwater render matches to Monte Carlo noise. For cube
scenes at 1--9\,m we search 675 candidate waters and refit paints and
light for each one. The alternatives that match agree on chromaticity to
0.3--3\,\% and on 88--99\,\% of brightness orders, while absolute
brightness is off by about 7\,\%.

On 485 real chart crops the 17 waters
within 2\,\% of the best cost agree on chromaticity within 1.2\,\% and
keep 99.3\,\% of brightness orders, while the restored level spreads
from $-1$ to $+11$\,\% (\cref{fig:ladder}). This spread is the largest
relative error of a channel share, not rg units. At Mediterranean A, the SQUID site with eight
images and no near range, the kept waters spread 17\,\% in
chromaticity and keep 82\,\% of brightness orders, so the split fails
there and range spread is part of the condition. How much the 1.2\,\% depends on the criterion
is measured in \cref{sec:s-h1audit}. We count H1 as
partly supported: chromaticity and brightness order can be recovered
from one image with range, but absolute level and reflectance
cannot. A benchmark that scores absolute brightness
therefore ranks restorers partly on a quantity one image does not fix.

\paragraph{H2: Removing the water needs more than one gain per color
channel.} H2 is stated as the assumption that would make our baseline
unfair: if removing the water needed much more than a gain, giving the
gain to every row would hand the raw frame most of a restorer's work.
Rejecting H2 therefore means that one gain per channel is enough. The
spectral model of \cref{sec:null} answers this for one distance: a per-channel map leaves at most 2.8\,\% error out to
10\,m in Red Sea water (patch left out) and at most 1.1 rg units of
chromaticity at 4\,m in six Jerlov and coastal waters.

The gain changes with distance, but a benchmark applies one gain per
image, so we also test it across the range spread inside real frames.
We used 39 SQUID frames from four sites with 2--5 DGK charts each, an
in-frame range spread of 2.1--6.4\,m and stereo range. On these
frames an oracle gain per chart, fitted to truth, does not improve
chromaticity over one gain per image on the same patches. The median
goes from 4.79 with one gain per image to 4.96 with one gain per chart.
Paired per image, one gain minus the per-chart gain is a median
$-0.56$ [$-0.92$, $0.03$] rg units (90\,\% bootstrap over sites), so
one gain is, if anything, slightly better. The paired change and the
difference of medians differ in size, but neither shows a benefit from
fitting each chart separately. Both gains are fitted in-sample on the
same patches, and the per-chart gain can still score worse because
each gain is fitted to log RGB over the patches. Log-RGB residuals are
not chromaticity error, so an in-sample fit need not lower the score
we report.

In simulated cube scenes (72 views in four fitted waters, in-frame
spread 0.4--7\,m) an oracle gain per 1\,m range bin changes
chromaticity by 0.0 [0.0, 0.09] (paired), and 0.0 [$-0.17$, 0.0] with a
seafloor added. Near and far objects in one frame need almost the same
cast. What one gain leaves is an additive veil, present already at one
range: an oracle gain and offset per channel and range bin brings SQUID
from 4.79 to 1.46 rg units (leave-one-out 4.9 to 1.7). We therefore
reject H2: one gain per channel removes the water from the direct signal, at each
distance and across the range spread of real frames. What a gain
cannot remove is backscatter, which is an offset.

\paragraph{H3: The attenuation seen in images equals the water's beam
attenuation $c$.} Restorers and
data generators treat the attenuation seen in an image as the water's
beam attenuation $c$. We reject this. We rendered flat disks of 1\,cm to infinite radius
at 1--12\,m and measured the attenuation the image shows. In green,
at 4\,m, it is 0.80\,$c$ for
1\,cm, 0.31\,$c$ for 1\,m and 0.26\,$c$ for a plane ($c=0.175$\,m$^{-1}$).
The bands are narrow, so band
integration~\cite{akkaynak2017space} cannot explain the drop. The
cause is forward scatter, which lands back in the target's own image,
and the curves for all disk sizes collapse onto one when plotted
against angular size. On the real frames the chart's attenuation
matches the renderer at 3--8\,m (0.138 against 0.138\,m$^{-1}$, 30\,\%
below $c$); \cref{sec:s-ceff} gives that measurement and where it
fails. A per-scene
attenuation, as Sea-thru fits~\cite{akkaynak2019seathru}, describes
the target as much as the water. For that reason the benchmark scores
the restored color and never the estimated water.

\paragraph{H4: Forward scatter is negligible.} Per-channel models used
for restoration and synthetic training keep the direct signal and
backscatter and drop the forward term of the Jaffe--McGlamery
model~\cite{mcglamery1980,jaffe1990}. We reject this. When we split the
1000 rendered scenes into components, forward scatter carries
40--44\,\% of each object's signal in the fitted Red Sea water and
51--57\,\% in Jerlov II, III and coastal water. The share is 22--26\,\%
in Jerlov IB and 1--3\,\% in Jerlov I; it is a whole-image share over
object pixels, computed per channel. In coastal water beyond 2--4\,m
forward scatter exceeds the direct signal. Without it, that is, with
backscatter plus the computed direct signal of the same render
(\cref{sec:s-seathru}), Sea-thru's chromaticity error more than halves
(3.98 to 1.53 rg units, better in 965 of 1000 scenes). A first test
on 24 scenes had found the same (16--33\,\%, 3.7 to 1.8). The image
without forward scatter follows Sea-thru's own model, so part of this
drop is built in (\cref{sec:s-seathru}). On real charts, training data
without forward scatter lose 45--72\,\% of their gain over the raw
frame (\cref{sec:train}), but that arm also lacks render noise, and
the two causes are not separated (\cref{sec:s-fsoff}).

\paragraph{H5: Restorer rankings on twin renders match rankings on real
photographs.} On a
frame-matched twin of the dive (58 views), sixteen restorers rank as
on the real frames at Kendall $\tau=0.68$ [0.59, 0.73] on chromaticity, where random
rankings stay within $|\tau|\le0.30$, but only at $-0.02$ on RGB. At other waters
the agreement depends on the site: 0.58 at SQUID and 0.65 at Florida A
within 1.5\,m, but 0.32 over Florida A's full range. Levels do not
transfer at any site. The main paper's range,
0.32--0.68, covers only twins rendered in water fitted in another
session. A SQUID twin rendered in the water fitted to the
same frames reaches 0.73 (\cref{tab:s-multi-rank}); it is in-sample
and so not counted in that range. \Cref{sec:s-multi} relates
this to the twin's own error.

\paragraph{H6: Against exact truth, PSNR ranks restorers like
chromaticity error.} On the frame-matched twin of the Red Sea dive the
truth is the rendered water-free radiance, so no reference error can
explain a disagreement. Across the sixteen methods, Kendall $\tau$
between PSNR and chromaticity error is $-0.38$ to $+0.04$ at the three
twins (\cref{tab:s-multi-psnr}). Scaling the truth itself by
$0.82\times$ leaves chromaticity unchanged and costs as much PSNR
(30\,dB) as a hue rotation of 7.8 units, about 15$^\circ$. Level
carries 0.43 of the PSNR variance across method medians, and H1 shows
that one image does not fix level. We reject H6. \Cref{sec:s-psnr}
gives the decomposition and the perturbations, and \cref{sec:s-multi}
the two further waters.

\section{Per-site validation}
\label{sec:validfull}

\Cref{tab:valid} reports one held-out error per site, and
\cref{sec:valid} mentions two modeling choices made after seeing
held-out errors. Both were made at Southeast Asia A, and we describe
them first so that the reader knows which fits were adjusted before
seeing how well the fits predict. At the other sites the held-out
level error is 0.13--0.18 and chromaticity is predicted to 0.6--2.8 rg
units, and a fitted water moved to another camera or depth works in
six of twelve pairs.

\paragraph{Choices made after seeing held-out errors.} (i) At Southeast
Asia A we first modeled the light as an overcast sky. The logged
capture time puts the sun 2.8$^\circ$ above the horizon, and a low sun
plus sky lowered held-out level error from 0.166 to 0.131, with
absorption pinned to three same-day radiometer casts. (ii) The
particle-scattering spectrum, modeled as
\begin{equation*}
  b_p(\lambda)\propto(550/\lambda)^{\eta},
\end{equation*}
then got its slope as one
extra free parameter, fitted on the near half ($\eta=1.36$, against
$\eta=1$ before). This gives held-out level 0.125\ci{0.097}{0.147} and
chromaticity 0.58\ci{0.50}{0.65} rg units, against 0.131 and 0.88 with
$\eta=1$. On color this ties the per-channel model (0.59), while on
level that model is still better (0.084). The color error had been a
backscatter that was not blue enough, and the steeper slope makes the
backscatter bluer. Beyond 1\,m the model remains 10--14\,\% too bright
in every channel. The distances are not the cause, because the RAW
files agree with the processed patches to 1\,\%, and a measuring tape in two frames agrees with the distance map to 2--4\,\%.
\Cref{tab:valid} reports the fit after both changes.

\paragraph{The other sites.} Validation uses six real sets, two for
each water type: clear (Red Sea dive, Red Sea 2017), moderately turbid
(Mediterranean A and B, SQUID sites) and turbid (Southeast Asia A,
Florida A), with five cameras. At the Red Sea dive (four charts, RAW)
far frames are predicted at 0.047\ci{0.044}{0.051}, and every training
split lands on the same water. \Cref{tab:valid} gives no chromaticity
for this dive; on its 58 benchmark frames the frame-matched twin is
off by a median 0.50 rg units per method (\cref{tab:s-multi-rank}).
In the other five waters held-out level error is 0.13--0.18. Most of
it is light that changes from frame to frame, which a fixed gain
cannot follow: after one scale per frame the error is 0.023 at the Red
Sea dive and 0.036--0.060 at the Mediterranean sites.
Chromaticity is predicted at 0.6--2.8 rg units at every site scored for
color. Florida A uses a joint fit with a second chart set from the same
dive, which lowers far-chart color error from 2.2 to 1.9 but does not
reproduce the fade of the farthest card at 4.3\,m. The two Red Sea 2017
cameras (Sony RX100\,IV, Nikon D810) fit one shared water better than
separate fits. At the SQUID sites the camera curves are not the cause
of the remaining error (\cref{sec:s-curves}).

\paragraph{Where it falls short.} Level is worst at Red Sea 2017 (up to
0.18) and Mediterranean B (0.15). Horizontal views constrain the water
along the line of sight better than the light coming down from the surface, and this shows in two
places. At Florida A the depth is not identified, since the cost is
flat over 5--15\,m, and at the Red Sea the model $K_d$ in the blue is
0.6--0.75$\times$ the measured one.

\paragraph{Extrapolation at the SQUID sites.} The extrapolation result of
the main paper comes from one site, so we repeated the near/far
protocol of \cref{sec:necessary} at Mediterranean B, whose charts
span 1--14\,m. We fitted both models below 3\,m and tested them at
$\ge$5\,m and $\ge$6.5\,m, that is, at 3.1 and 4.0$\times$ the fitted
range. The twin's chromaticity error is 0.91 and 0.94 rg units against 4.10 and 6.53 for
the per-channel model, better on 58 of 58 and 45 of 45 charts. From 1.6
to 2.9$\times$ the per-channel model is better in all nine SQUID cells
(by 0.7 to 1.9 units), so the crossover lies between about two and three
times the fitted range. The result depends on the training charts: the
far-chart error at Mediterranean B is 0.91 with the $<$3\,m fit and
2.2--3.4 with $<$4\,m or $<$6\,m.

The main paper gives two chromaticity ranges for Red Sea 2017,
1.4--2.5 in \cref{tab:valid} and 1.1--1.9 in
\cref{sec:necessary}. They come from two different splits of the
same charts: the table uses a near/far split of the site's charts,
while the extrapolation test fits below 3\,m and tests at 5--12\,m.

\paragraph{Extrapolation in turbid water.} In turbid water the result
is mixed. At Florida A the twin wins at 3.1 and 3.5$\times$ the fitted
range but loses at 2.6$\times$, and at Southeast Asia A, whose charts
end at 2.2\,m, the per-channel model is better on every split.

\paragraph{A water moved to another camera or depth.}
The main paper states that a fitted water moved to another camera or
depth works in only six of twelve pairs (\cref{sec:valid}). At Red Sea
2017 we took the water fitted to one camera-and-depth set (Sony or
Nikon, 2 or 6\,m), refitted only light and gains on another set's
charts below 3\,m, and scored the far charts. The twin is better in 6
of 12 source--target pairs and the per-channel model in the other 6. The split follows the target depth:
the twin wins every pair whose target is at 2\,m (by 0.9--2.2 rg
units), and the per-channel model every pair whose target is at 6\,m
(by 0.1--2.4).

\section{The PSNR audit in full}
\label{sec:s-psnr}
H6 of the main paper (\cref{sec:psnr}, \cref{fig:metric}) states
that, against exact truth, PSNR does not rank restorers like
chromaticity error. On real photographs a disagreement between PSNR and
color could always be blamed on the reference image, so we run the
audit where the reference is exact, on the twin of the Red Sea dive,
and in \cref{sec:s-multi} we repeat it at two further waters. This
frame-matched twin (H5 in \cref{sec:test}) has 58 rendered views in
the water fitted to these frames, each with its exact inherent
radiance. We score sixteen methods: the twelve networks,
Sea-thru, gray world, offset removal and no correction.

We compute PSNR as the restoration literature does, on object pixels
of 8-bit sRGB display images. The reference is the
rendered water-free radiance at the input's exposure (99th percentile
mapped to 0.9), and the output is shown at the same exposure. We also compute PSNR after one fitted exposure scalar (PSNR$_s$) and
after a fitted per-channel gain (PSNR$_g$), as well as SSIM, UIQM and
UCIQE. Chromaticity error is computed in rg units, both after the
leave-one-out per-channel gain and on the output as it is.

\paragraph{Rank agreement.} We measure agreement as Kendall $\tau$
between each metric's method medians (high is good) and chromaticity
error (low is good), signed so that $+1$ means the metric ranks like
color. Intervals come from a paired bootstrap over views with 2000
draws. We also count pairwise flips. Among all pairs of methods on the same
view whose chromaticity differs by at least 0.5 units, a flip is a
pair in which the metric prefers the member with the worse color.

\paragraph{Decomposition.} To see what PSNR responds to, we split it
into three parts,
\begin{equation*}
  \mathrm{PSNR}=\mathrm{PSNR}_g-(\mathrm{PSNR}_g-\mathrm{PSNR}_s)
  -(\mathrm{PSNR}_s-\mathrm{PSNR}),
\end{equation*}
which we read as structure, cast and level. The share
of each part is
\begin{equation*}
  \mathrm{cov}(\text{part},\mathrm{PSNR})\,/\,\mathrm{var}(\mathrm{PSNR}),
\end{equation*}
and the three shares sum to one; they are covariance shares, not an orthogonal ANOVA.
Over method medians the shares are 0.43 for level, 0.11 for cast and
0.46 for structure, and within views they are 0.41, 0.06 and 0.53.
Across methods, the level part correlates with chromaticity error at
$-0.43$, the cast part at $+0.53$ and the structure part at $-0.04$,
and PSNR as a whole at $-0.04$. Level, the part that one image does not
fix, thus carries the largest share of PSNR.

\paragraph{Perturbations.} The cleanest test changes the truth itself
and asks how much PSNR each change costs. On 20 views we apply three
kinds of change to the rendered truth. The first is a global gain of
0.5--2$\times$. The second is a cast that preserves luminance,
$\exp(t\,u)$ with $u\perp(1,1,1)$ in log RGB, toward blue-green or
red. The third rotates linear RGB about the gray axis by
0--30$^\circ$. To compare changes at equal PSNR, we interpolate each
view's curve and take the median over views. At 30\,dB, an exposure of 0.82$\times$, which leaves chromaticity at
0, costs as much as casts of 2.9 and 4.0 units or a rotation of 7.8
units. At 25\,dB the exposure is 0.70$\times$ against 4.5, 7.8 and
13.5. A gain at the edge of the brightness interval of H1
(1.132$\times$) scores 33.6\,dB.

\begin{table}[t]
  \centering
  \small
  \setlength{\tabcolsep}{3pt}
  \begin{tabular*}{\linewidth}{@{}l@{\extracolsep{\fill}}rrrrr@{}}
    \toprule
    method & chrom. & PSNR & PSNR$_s$ & SSIM & UIQM \\
    \midrule
    offset removal & 1.65 & 13.58 & 17.37 & 0.208 & 2.78 \\
    gray world & 1.93 & 13.89 & 14.26 & 0.250 & 3.67 \\
    no correction & 1.93 & 15.10 & 17.79 & 0.290 & 3.04 \\
    Sea-thru & 2.06 & 11.95 & 14.03 & 0.272 & 3.56 \\
    Reti-Diff & 2.73 & 13.30 & 12.83 & 0.220 & 3.41 \\
    Semi-UIR & 2.90 & 14.40 & 13.68 & 0.251 & 3.23 \\
    Shallow-UWnet & 2.95 & 14.29 & 15.58 & 0.308 & 3.58 \\
    WWE-UIE & 3.03 & 15.79 & 15.61 & 0.346 & 3.46 \\
    U-shape & 3.27 & 13.80 & 15.16 & 0.267 & 3.40 \\
    WaterNet & 3.71 & 13.57 & 15.32 & 0.262 & 3.47 \\
    Spectroformer & 3.77 & 14.16 & 13.36 & 0.256 & 3.47 \\
    FUnIE-GAN-UP & 3.86 & 14.16 & 15.65 & 0.320 & 3.41 \\
    Deep SESR & 3.98 & 13.50 & 15.36 & 0.289 & 3.44 \\
    Phaseformer & 4.44 & 13.59 & 13.88 & 0.258 & 3.62 \\
    WaterMamba & 4.84 & 15.41 & 14.55 & 0.304 & 3.47 \\
    FUnIE-GAN & 5.77 & 13.06 & 13.51 & 0.242 & 3.37 \\
    \bottomrule
  \end{tabular*}
  \caption{On the Red Sea twin, PSNR does not fall as chromaticity
  error rises. 58 views, medians. Chrom.:
  rg$\times$100 after the leave-one-out gain (lower is better); under
  this gain gray world and no correction coincide. PSNR in dB on 8-bit
  sRGB at the input's exposure; PSNR$_s$ after one exposure scalar.
  Sorted by chromaticity. WWE-UIE and WaterMamba, ranked 8th and
  15th on color, have the two highest PSNR.}
  \label{tab:s-psnr}
\end{table}

\paragraph{Caveats.} The audit above uses one twin. At the two other
twins of \cref{sec:s-multi} the level share is not reproduced
($-0.13$ to $+0.28$), but the rank failure is. The dB values depend on
the display construction, while the fact that PSNR penalizes level
does not. On real charts no
pixel-level truth exists, so only no-reference scores are tested there
(Section~\ref{sec:psnr}, \cref{sec:s-metrics}). Ranking the methods
by their median UIQM, with color scored as output and no gain, gives a
Kendall $\tau$ with the chromaticity ranking of $-0.39$ at the Red Sea
dive, $-0.02$ at SQUID, $-0.01$ at Southeast Asia A and $+0.22$ at the
five dives; colorfulness is reversed at all four ($-0.22$ to $-0.75$).
The $+0.34$ of \cref{sec:s-metrics} is a different quantity, a
within-image correlation after the chart-fitted gain; both show that
the sign of UIQM's relation to color is not stable. Exposure-aligned
PSNR leans toward color
on the twin ($\tau=+0.19$ after the gain) but flips to $-0.42$ when color
is scored as output, so no fixed RGB score stands in for chromaticity.

\section{Training-data synthesis in full}
\label{sec:trainfull}
In \cref{sec:train}, a U-Net trained only on spectral renders beats
the raw frame on the Red Sea dive, at SQUID and on the coastal pool,
and the same net trained on per-channel synthesis never does. The
coastal pool consists of the two turbid sets of \cref{sec:s-coastal},
Southeast Asia B and Florida B (315 images), scored together. Since
the comparison is only as good as the training data behind it, we
describe the rendered set before we compare the two kinds of
synthesis with everything else held fixed.

\subsection{Cubes and Spheres}
\label{sec:cubesS}

\begin{figure}[t]
  \centering
  \includegraphics[width=\linewidth]{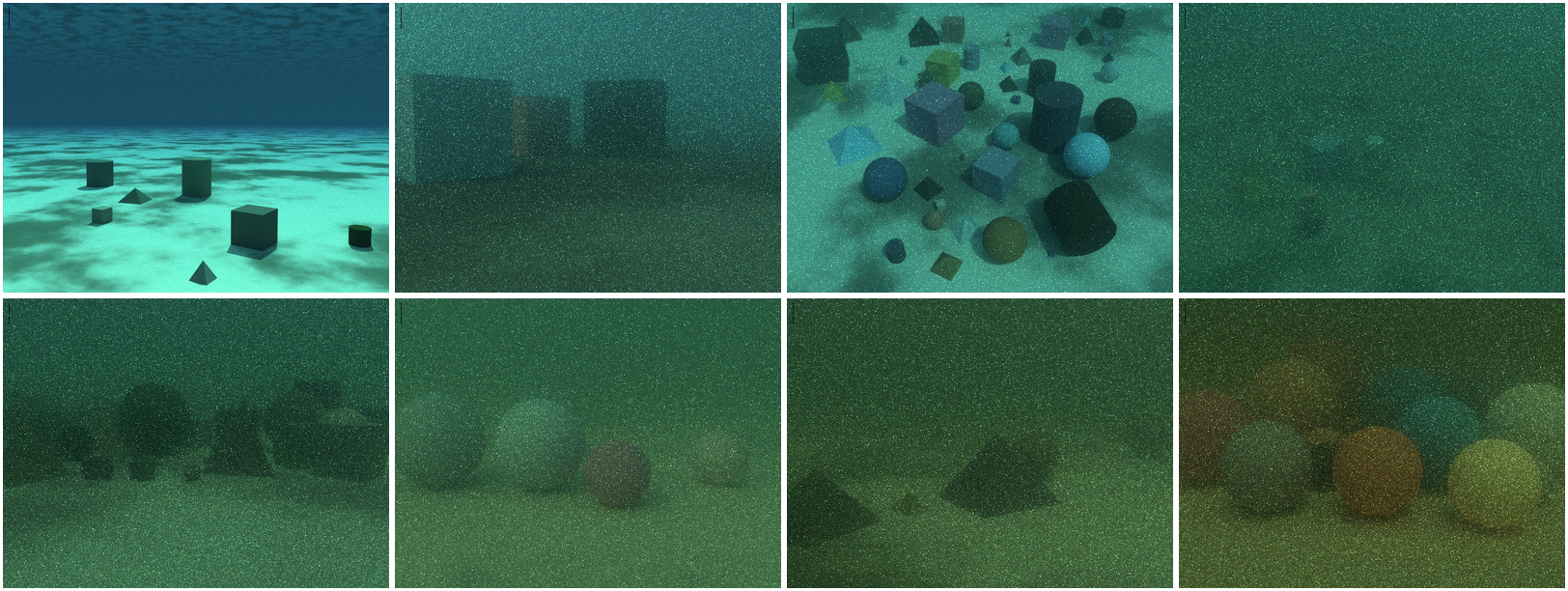}
  \caption{The rendered set spans clear ocean to turbid coastal water:
  one Cubes and Spheres scene in eight of the eleven waters, from clear ocean (Jerlov I, top left) to turbid coastal
  (Jerlov 9C, bottom right). Linear camera
  RGB with one exposure per image, sRGB gamma, no white balance, so the
  cast is the water's. Each scene comes with 31-band spectra, range and
  exact inherent radiance.}
  \label{fig:cubes}
\end{figure}

The renderer that we validate on charts can also generate training
data. We call the generated set \emph{Cubes and Spheres}. Each scene places
painted solids (cubes, spheres, cylinders, pyramids and
tetrahedra) on a sand, rubble or algae floor. A scene has few (5--8) or many of them,
painted with the 18 in-situ DGK spectra, Heron Reef coral, algae and
sponge spectra or ColorChecker spectra, and is seen in horizontal or
oblique views at camera depths of 1.5--20\,m in daylight. Each scene is
rendered in one of eleven waters: Jerlov I, IA, IB, II, III and coastal
1C, 3C, 5C, 7C, 9C~\cite{solonenko2015jerlov}, and the fitted Red Sea
water. Every scene has at least five objects within 8\,m (median 18.5).
Each scene comes with the underwater spectral image, its inherent
radiance, which serves as truth, and the in-air image in 31 bands (400--700\,nm in 10\,nm steps, both ends
included; the chart fits of \cref{sec:valid} use 30 bands over the
same interval) at 640$\times$480 from 4 independent passes. It also includes range,
depth, normals, masks, reflectance and linear Sony A7C\,II camera
RGB. The released set has 1000
scenes (74--105 per water, none failed), with a fixed split: 764 for
training, 81 held out within the training waters, and 155 in two whole
water types (Jerlov IA and 7C) that training never sees. The generator
renders about 60 scenes per hour on two GPUs. \Cref{fig:cubes} shows one
scene in each of eight waters.

\subsection{Spectral against per-channel synthesis}

Networks trained on these renders with a target that included
brightness lost to the raw frame on the real Red Sea charts (17.9
against 16.5\,\% RGB error). H1 (Section~\ref{sec:test}) suggests why:
the target asked for a quantity that one image does not fix. We
therefore keep everything standard and change only the target.

\paragraph{Setup.} We use a plain U-Net~\cite{ronneberger2015unet} with
four levels and 7.8\,M parameters. It takes linear camera RGB, with no
range map, and outputs through a softmax head the per-pixel
chromaticity of the at-depth inherent radiance $L$,
\begin{equation*}
  r_c=\frac{L_c}{L_R+L_G+L_B}.
\end{equation*} The loss is the angular error against
the rendered truth on object pixels. We train for 20k steps on 463 renders paired with
their truth, with crops, flips, gain, exposure and noise augmentation. These renders come from an earlier pool made with the same
generator; the released 1000-scene set came later, and its 764-scene
training split was not used for this net. We did not retrain it on the
released split. We held out three waters and the
Southeast Asia A fit, one scene layout and the 58-view twin. No real image
was used for training or checkpoint choice. For scoring, the output
gets the brightness of the input $F$ (Section~\ref{sec:scores}),
\begin{equation*}
  X_c=r_c\,(F_R+F_G+F_B).
\end{equation*}

\paragraph{Per-channel arm.} We train the same net on the same
scenes, object radiances, range, steps and augmentation, changing only
how the water is put on. Each channel $c$ is formed as
\begin{equation*}
  F_c=L_c\,e^{-\beta_c z}+B_c\,(1-e^{-\beta_c z}),
\end{equation*}
with camera-weighted Jerlov coefficients of the same waters, as in UWCNN~\cite{li2020uwcnn}. This arm is favored,
since it borrows the renderer's in-situ light. We train three seeds per
arm. In renders, held-out waters fall from 4.89 to 3.01
with spectral training and to 4.44--4.83 with Beer--Lambert; on the
twin the Beer--Lambert arm is worse than raw on 58 of 58 views. True
range as a fourth input adds almost nothing.

\paragraph{Real charts.} \Cref{tab:arms} gives the result. The render-trained net beats
the raw frame on the Red Sea dive ($-0.75$ $[-0.90,-0.60]$, 58 of 58
frames), at SQUID ($-0.95$ $[-1.25,-0.78]$, 41 of 42) and on the coastal
pool ($-1.49$ $[-2.08,-0.28]$, 240 of 315), and is worse on the five
dives ($+0.40$ $[+0.20,+0.88]$). The Beer--Lambert arm never beats the
raw frame and is worse than the spectral arm on every source, also on
153 further real images ($-1.39$ $[-1.55,-1.23]$). RGB error is
unchanged for every arm, because none of them restores brightness.

\begin{table}[t]
  \centering
  \small
  \setlength{\tabcolsep}{3pt}
  \begin{tabular}{@{}lrrrr@{}}
    \toprule
    real source ($n$) & raw & offset & spectral & B--L \\
    \midrule
    Red Sea (58) & 2.42 & 1.33 & 1.49$^*$ & 2.68 \\
    SQUID (42) & 4.95 & 3.82 & 3.62$^*$ & 4.66 \\
    Coastal (315) & 7.03 & 5.91 & 4.96$^*$ & 7.80 \\
    Five dives (121) & 2.66 & 2.01 & 2.90 & 3.82 \\
    \bottomrule
  \end{tabular}
  \caption{Trained on spectral renders, the U-Net beats the raw frame
  on three of four real sources; trained on Beer--Lambert synthesis it
  never does. Chromaticity error (rg$\times100$, median), mean of three
  seeds. Spectral / B--L: the same U-Net trained on
  spectral renders / per-channel Beer--Lambert synthesis. $^*$: better
  than raw (90\,\% interval).}
  \label{tab:arms}
\end{table}

\paragraph{What the arms show.} With network, target and scenes fixed,
spectral renders transfer to real charts and Beer--Lambert synthesis
does not. We do not claim that the net is a better restorer than
offset removal, and the numbers do not support it. Offset removal is
better on the Red Sea dive (paired $+0.24$\ci{0.16}{0.32}) and on the
five dives ($+0.92$). At SQUID and on the coastal pool the net has the
lower median (3.62 against 3.82, 4.96 against 5.91), but the paired
differences between the net and offset removal, $-0.16$\ci{-0.41}{0.10}
and $-0.60$\ci{-1.17}{0.24}, include zero. These are the two ties with
offset removal in the main paper. Against the raw frame the net is
better at both sources (\cref{tab:arms}).

\begin{figure*}[t]
  \centering
  \includegraphics[width=0.9\linewidth]{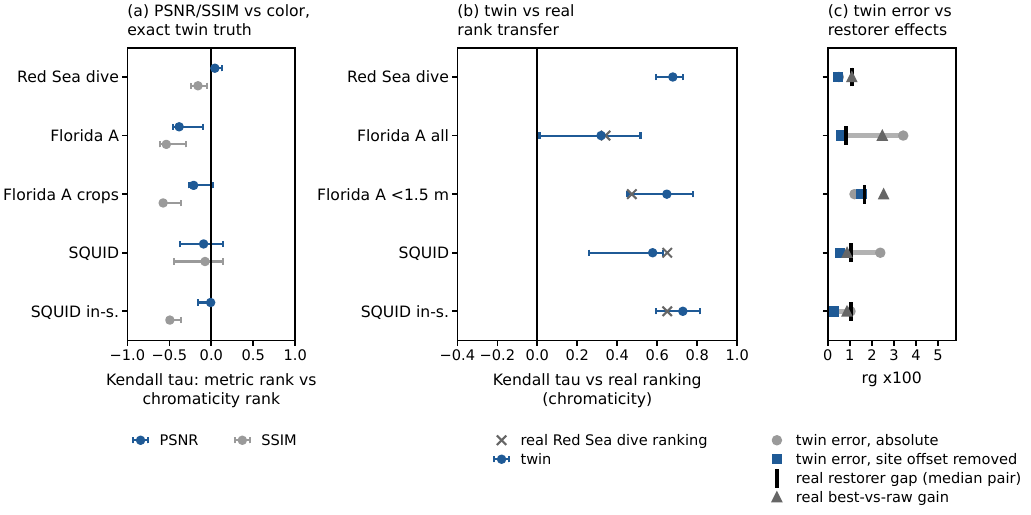}
  \caption{At all three waters, PSNR and SSIM do not rank the methods
  as chromaticity does. Frame-matched twins. (a) Kendall $\tau$ between
  the method ranking by PSNR or SSIM and the ranking by chromaticity
  (exact twin truth, 90\,\% bootstrap intervals over views). (b) Twin
  ranking against real ranking on chromaticity; crosses: the real Red
  Sea ranking used as a predictor of the other sites. (c) Twin error
  per method, absolute (circles) and after removing one offset per site
  (squares), against the median gap between two real restorers (bars)
  and the real best-versus-raw gain (triangles); rg$\times$100.}
  \label{fig:s-multi}
\end{figure*}

\begin{table*}[t]
  \centering
  \small
  \setlength{\tabcolsep}{4pt}
  \begin{tabular}{@{}lrllrrrr@{}}
    \toprule
    twin & views & $\tau$ PSNR & $\tau$ SSIM & flips & reversals & PSNR pick (\%) & level \\
    \midrule
    Red Sea dive & 58 & $+0.04$ [$-0.01$, $+0.13$] & $-0.16$ [$-0.24$, $-0.05$] & 48 & 6 & $+1.43$ (100) & $+$0.43 \\
    Florida A & 34 & $-0.38$ [$-0.46$, $-0.10$] & $-0.54$ [$-0.61$, $-0.31$] & 58 & 2 & $+0.72$ (68) & $-$0.13 \\
    Florida A, far crops & 34 & $-0.21$ [$-0.27$, $+0.02$] & $-0.57$ [$-0.56$, $-0.36$] & 56 & 1 & $+0.00$ (35) & $+$0.28 \\
    SQUID & 28 & $-0.09$ [$-0.38$, $+0.14$] & $-0.07$ [$-0.44$, $+0.14$] & 59 & 10 & $+0.00$ (25) & $+$0.11 \\
    SQUID, in-sample & 28 & $-0.01$ [$-0.16$, $+0.03$] & $-0.49$ [$-0.53$, $-0.36$] & 56 & 11 & $+0.23$ (50) & $+$0.11 \\
    \bottomrule
  \end{tabular}
  \caption{Against exact truth at three waters, PSNR does not track
  chromaticity. $\tau$: Kendall
  $\tau$ of the metric's method ranking with the chromaticity ranking
  (after the leave-one-out gain), 90\,\% bootstrap interval. Flips:
  share of within-view method pairs ${\ge}0.5$ units apart in which
  PSNR prefers the color-worse one (\%). Reversals:
  number of methods whose median PSNR is above gray world while their
  chromaticity is worse. PSNR pick (\%): chromaticity of the per-view
  PSNR-best method minus no correction (median), and the share of views
  where it is worse. Level: covariance share of the absolute-level
  term in between-method PSNR variance (\cref{sec:s-psnr}); it is large
  only at the Red Sea dive, so the main paper does not claim that PSNR
  mostly measures level, only that it does not track color.}
  \label{tab:s-multi-psnr}
\end{table*}

\section{PSNR and rank transfer at three waters}
\label{sec:s-multi}
H5 and H6 (\cref{sec:test,sec:psnr}) rest on twins at three
waters, and the Red Sea result holds at the other two: at no twin does
PSNR rank the methods as chromaticity does, and most of each twin's
own color error is one offset per site. The Red Sea dive gives the
clear water, and here we repeat the analyses of \cref{sec:s-psnr} on
frame-matched twins of a moderately turbid and a turbid water. Each
twin has exact truth, the rendered
in-situ radiance, and we score it on the same 16 methods, or on 15 at
Florida A, which has no Sea-thru outputs. We call a twin
``in-sample'' when it uses the water fitted to the same frames; the
others use the water from another session or burst. Florida A twins use the water of an earlier
fit than \cref{tab:valid}; the newer fits were not rendered with
restorer outputs. Southeast Asia A has no such twin.

\paragraph{PSNR and SSIM.} \Cref{tab:s-multi-psnr} and
\cref{fig:s-multi}(a) give the rank agreement at each twin. No twin has a PSNR interval above $+0.14$, and
no point estimate above $+0.04$. SSIM is negative at every
twin and significantly so at the Red Sea dive, Florida A and SQUID
(in-sample). The Florida A far-crop SSIM interval excludes its point
estimate, an artifact of the percentile bootstrap on tied ranks; the sign is
not in doubt. At SQUID the per-view PSNR pick is usually no correction
itself, so its median difference is zero. Perturbing each twin's own
truth gives the same equal-PSNR comparison as on the Red Sea dive: at
30\,dB an exposure of 0.84$\times$ (chromaticity 0) against a
blue-green cast of 4.1--4.5 units, a red cast of 5.2--5.5 and a hue
rotation of 4.4--6.6 (Florida A 4.45/5.46/6.62, SQUID 4.11/5.21/4.43;
20 views each).

\begin{table*}[!t]
  \centering
  \small
  \setlength{\tabcolsep}{4pt}
  \begin{tabular}{@{}lrlrrrrrr@{}}
    \toprule
    twin & frames & $\tau$ twin vs real & prior & twin err. & err.\ $-$ offset & real gap & best gain & gaps $>$ err.\ [\%] \\
    \midrule
    Red Sea dive & 58 & 0.68 [0.59, 0.73] & -- & 0.50 & 0.46 & 1.10 & 1.09 & 80 \\
    SQUID & 28 & 0.58 [0.26, 0.63] & 0.65 & 2.38 & 0.55 & 1.06 & 0.87 & 81 \\
    SQUID, in-sample & 28 & 0.73 [0.59, 0.81] & 0.65 & 1.03 & 0.28 & 1.06 & 0.87 & 86 \\
    Florida A, all & 25 & 0.32 [0.01, 0.52] & 0.34 & 3.42 & 0.62 & 0.82 & 2.47 & 60 \\
    Florida A, $<$1.5\,m & 9 & 0.65 [0.45, 0.78] & 0.47 & 1.21 & 1.52 & 1.66 & 2.53 & 55 \\
    \bottomrule
  \end{tabular}
  \caption{Most of the twin's error is one offset per site; without
  it, most real restorer gaps exceed it. Chromaticity, rg$\times$100. $\tau$: Kendall $\tau$ between twin and real method
  medians over matched frames, 90\,\% paired bootstrap. Prior: $\tau$ of
  the real Red Sea ranking with this site's real ranking. Twin err.:
  per-method median $|$twin $-$ real$|$; err.\ $-$ offset: the same
  after removing one site offset (difference of medians). Real gap:
  median $|$difference$|$ between two real restorers. Best gain: real
  best method versus no correction. Last column: share of real method
  pairs whose gap exceeds the offset-removed twin error.}
  \label{tab:s-multi-rank}
\end{table*}

\paragraph{Rank transfer and the error bar.} \Cref{tab:s-multi-rank}
and \cref{fig:s-multi}(b, c) compare the twin's error with the gaps
between real restorers. The absolute twin error is as large as
the real gaps between restorers at every site but the Red Sea dive, so
absolute twin scores cannot rank close methods. Most of the error is a
common offset per site, and after removing it 80--86\,\% of real method
pairs differ by more than the twin error at the Red Sea dive and SQUID,
and 60\,\% at Florida A. The error bar does not explain every case:
within 1.5\,m at Florida A
the offset-removed error is large (1.52) and transfer still holds
(0.65), and over Florida A's full range the error is small (0.62) and
transfer is weak (0.32), where the far cards also show the twin's worst
color error (\cref{sec:validfull}).

A real ranking from another site is a strong baseline. The real Red
Sea ranking predicts SQUID (0.65) as well as the SQUID twin with
other-session water does, and the twin beats it only at Florida A near
range and with SQUID's in-sample water. Part of a ranking is therefore
a property of the restorers themselves, whatever the water. For this
reason we use the twin for what real data cannot give, exact truth for
metric tests, and rank restorers only on real charts.

\end{document}